\documentclass{article}
\usepackage{PRIMEarxiv}
\usepackage[utf8]{inputenc}
\usepackage[T1]{fontenc}
\usepackage{amsmath,amssymb,graphicx,booktabs,longtable,array}
\usepackage{url}
\graphicspath{{./figures/}}
\usepackage[hidelinks]{hyperref}
\usepackage{cleveref}
\title{Visually Similar, Materially Different: A Dataset for Robot Material Discrimination and Manipulation}
\newif\ifshowauthors
\showauthorstrue
\newcommand{\paperAuthors}{Jiahao Zhao, Chaofan Yang, Mingjun Yang, Bo Zhang}
\newcommand{\paperAffiliation}{School of Artificial Intelligence, Optics and Electronics (iOPEN), Northwestern Polytechnical University, Xi'an 710072, China}

\ifshowauthors
\author{\paperAuthors\\\parbox{.9\textwidth}{\centering\small\paperAffiliation}}
\else
\author{Author information to be added}
\fi

\begin{document}
\maketitle
\begin{abstract}
Robots often need to distinguish materials when objects share similar shapes and colors. In existing vision-language-action (VLA) evaluations, material identity may be correlated with object position and other appearance cues, making it difficult to tell whether a successful choice reflects material discrimination or reliance on correlated cues. We present a simulated RGB manipulation dataset that matches object shape and color while independently varying the requested material and object positions across paired scenes. Comparing choices across each group assesses whether a policy can consistently distinguish the target material after the positions are exchanged. The dataset spans 37 task collections and 7,400 demonstration entries, including a shared training view. Tasks progress from selecting an object or destination to repeated sorting and placement, and then to reasoning under coupled constraints. This structure supports the study of material discrimination across single decisions and longer interactions, and provides a basis for future closed-loop evaluation and exploration of richer sensory observations.
\end{abstract}

\section{Introduction}
Robots routinely use visual observations to decide what to grasp, where to place it, and how to arrange objects. In many settings, the candidates have similar shapes and colors, yet the task depends on their material. A white plastic block and a white wooden block, for example, may share the same dimensions and diffuse color. Their surface texture and reflectance can differ, but these cues may be subtle under changing illumination and viewpoints.

This ambiguity makes it difficult to tell what a successful manipulation reveals about a policy. A robot may select the requested block because it recognizes the material, or because that block consistently appears on one side of the workspace. Even when a policy identifies the right object, it may place it in the wrong container. To study material discrimination, demonstrations need to vary the requested material and its location in a controlled way, while preserving the relation between the instruction and the resulting action.

\begin{figure}[!t]
\centering
\includegraphics[width=\linewidth]{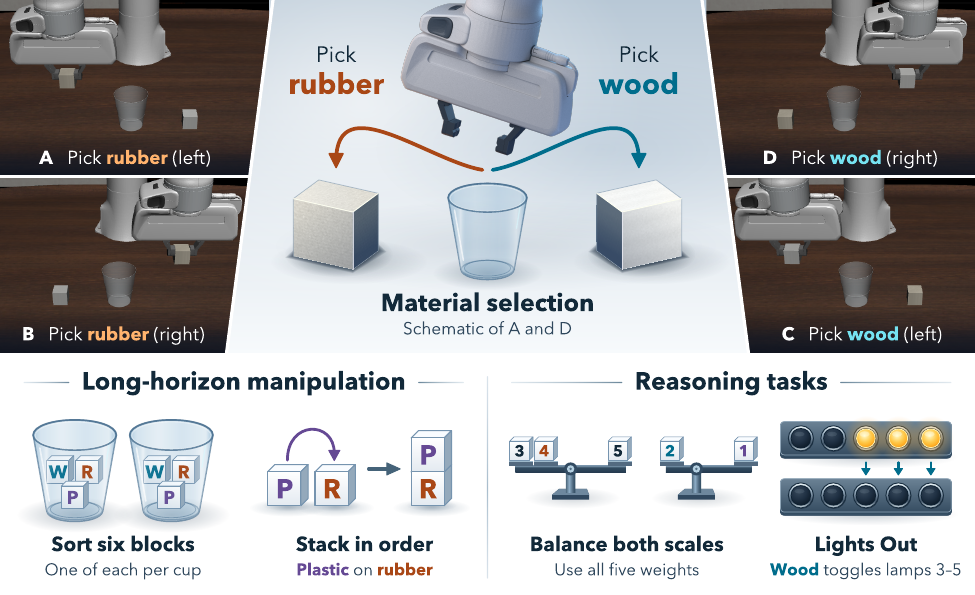}
\caption{From material selection to reasoning. Four simulated front-camera RGB views show a robot lifting the requested white block. A and D share one layout, while B and C exchange block positions. Parentheses indicate the observed grasp side. The center illustrates A and D. Lower diagrams show sorting and stacking wood, rubber and plastic, balancing two scales with prescribed weights, and switching off three lights with one press of the wood button.}
\label{fig:hero}
\end{figure}

The distinction also matters for where an error occurs. In a block-to-container task, the first grasp can reveal whether the robot selected the intended material, while the placement reveals whether it reached the correct destination. When the source object is fixed and the destination varies, the material-dependent decision occurs at placement instead. Comparing matched scenes makes it possible to examine these choices separately from the success of the overall motion. Figure~\ref{fig:hero} illustrates how the same material distinction can enter a single choice, a sequence of placements, or a task governed by shared constraints.

Consider two objects whose shape and color are held similar. If the requested material always occupies the left side, a policy can succeed by reaching left. Exchanging the objects while keeping the requested material fixed tests whether the selected side changes with the material. Changing the requested material while keeping the layout fixed provides the complementary comparison. Together, these conditions make the pattern of choices across a group informative about material discrimination. The same principle can be applied to a destination container, where the source remains fixed and the appropriate placement changes with the container material.

\newpage

We present a simulated RGB manipulation dataset that organizes these variations around material identity. To our knowledge, it is the first simulated RGB manipulation dataset to combine material discrimination among visually similar objects, matched variation of target material and position, and a task hierarchy spanning single selection, long-horizon manipulation, and reasoning under constraints. Scene design controls object shape and color while varying material-dependent surface properties. Matched groups cross target material with position, allowing choices to be compared across changes in instruction and layout.

The task hierarchy extends this design from selecting an object or destination to maintaining material-dependent goals over multiple actions. Sorting and stacking require successive choices as the scene changes. Constraint tasks further require coordinating choices through rules, such as allocating blocks to two balances that must be satisfied jointly. Across 37 collections, the dataset contains 7,400 demonstration entries, including a shared training view. It links language, RGB observations, robot states, and demonstrated actions at each level.

Our contribution is the combination of controlled visual material variation, matched target and position changes, and tasks that compose material selection into longer sequences and constraints. The resulting data supports future closed-loop evaluation of selection consistency, task completion, and constraint satisfaction. It also provides a setting in which richer spectral observations can be investigated as an additional source of material evidence.

\section{Related work}
\subsection{Embodied intelligence and robot learning}
Embodied intelligence studies how an agent uses observations and actions to achieve goals in a physical environment. For material-conditioned manipulation, this grounding includes identifying which instance has the material named in the instruction. Early language-conditioned systems such as CLIPort combine semantic representations with spatial pathways for tabletop pick-and-place actions~\cite{cliport}. SayCan instead combines language-model scores with learned skill affordances to select executable steps~\cite{saycan}. These approaches connect semantic grounding, geometric localization, and action feasibility. Material selection adds the need to distinguish candidates that share a similar shape and color.
 
Large-scale robot learning extends this connection across tasks and embodiments. RT-1 uses a transformer trained on real robot demonstrations to predict actions~\cite{rt1}. RT-2 represents actions in a vision-language model's output space, transferring knowledge from web-scale vision-language training to robotic control~\cite{rt2}. PaLM-E interleaves continuous sensor representations with language tokens to support embodied reasoning~\cite{palme}. These systems connect pretrained representations to interaction through action prediction, multimodal reasoning, and skill selection.
 
Data diversity is central to the development of generalist policies. Open X-Embodiment aggregates demonstrations across robot platforms and studies transfer with RT-X models~\cite{openx}. Octo provides an open generalist policy with a modular interface for adapting observations and actions~\cite{octo}. OpenVLA combines pretrained visual features and a language model in an openly available action policy~\cite{openvla}. Such systems make it possible to study a shared policy across scenes and instructions, while their performance on a particular distinction still depends on the observations and demonstrations available for that distinction.
 
Action modeling offers another axis of design. Diffusion Policy models action sequences through conditional denoising~\cite{diffusionpolicy}, and $\pi_0$ uses a flow model for continuous robot control~\cite{pi0}. $\pi_{0.5}$ extends $\pi_0$ through co-training on heterogeneous robot, web, and semantic prediction data to support generalization to new environments~\cite{pi05}. X-VLA uses learnable prompts for different data sources in a flow matching architecture, enabling a shared policy to adapt across robot embodiments~\cite{xvla}. These approaches provide generalist policies with which to investigate how material cues influence instruction following. In simulation, LIBERO organizes language-conditioned tasks to study knowledge transfer~\cite{liu2023libero}, while CALVIN emphasizes language-conditioned long-horizon manipulation~\cite{mees2022calvin}. SAPIEN supplies articulated, part-based interactive assets for studying embodied interaction~\cite{xiang2020sapien}. RLBench spans tasks from reaching to multi-stage manipulation and provides visual and proprioceptive observations~\cite{rlbench}. ManiSkill2 organizes diverse manipulation skills with RGB-D and point-cloud observation modes~\cite{maniskill2}. RoboCasa expands simulation to everyday kitchen tasks and combines human demonstrations with automated trajectory generation~\cite{robocasa}. These datasets organize variation in scenes, skills, and observations. Their task structures provide a foundation for studying how a common set of manipulation skills can serve different semantic and sequential goals.
 
\subsection{Multimodal fusion for manipulation}
Robot policies combine observations that differ in spatial coverage, timing, and the information they provide. A workspace camera localizes objects and destinations, a wrist camera observes the approach at close range, and proprioception identifies the robot configuration. These are complementary views of a manipulation scene. Depth, touch, and audio add different kinds of evidence, including geometry and contact events. How the policy combines them determines which information is available when an action is selected.

One approach organizes visual and language information around spatial representations. CLIPort combines a language-conditioned semantic pathway with a spatial pathway for pick-and-place prediction~\cite{cliport}. PerAct back-projects RGB-D observations into a voxel grid, combines the representation with language, and predicts discretized actions~\cite{peract}. 3D Diffuser Actor lifts visual features into a 3D scene representation using depth, then uses attention between visual, language, proprioceptive, and noisy action tokens to denoise a pose trajectory~\cite{diffuser3d}. For material selection, spatial alignment helps associate surface evidence with the object to which it belongs.

Token-based policies provide another mechanism for combining heterogeneous inputs. Octo tokenizes observations and task specifications, processes them with a transformer, and uses readout tokens to produce actions~\cite{octo}. Its attention masks accommodate missing observations and permit adaptation to new input and action spaces. OpenVLA combines features from two pretrained visual encoders with a language-model backbone for action prediction~\cite{openvla}. Combining visual representations enriches the features available from an image. Adding a sensor also introduces a measurement channel with its own sampling and alignment requirements.

Touch and audio illustrate why fusion depends on the interaction phase. FuSe encodes tactile images and audio spectrograms alongside visual observations, using language-grounded contrastive and generative losses to connect sensor combinations to shared semantics~\cite{fuse}. TacVLA adds contact-conditioned gating to activate tactile tokens when contact makes them informative~\cite{tacvla}. TacFiLM instead uses a pooled tactile embedding to scale and shift intermediate visual features in the vision encoders~\cite{tacfilm}. The choice of fusion mechanism determines where information enters the policy and whether its contribution changes with contact state.

Spectral sensing offers a complementary view of reflected light. RGB integrates broad wavelength ranges, depth primarily describes geometry, and thermal infrared can provide temperature-related cues. Near-infrared spectroscopy can reveal material-dependent variation, but a broad infrared image does not generally resolve a material spectrum. For material-conditioned manipulation, spectral measurements must be registered to the candidate objects they describe. Lighting, sensor response, and acquisition time influence this association. These considerations motivate future extensions of RGB selection data with aligned spectral observations.
 
\subsection{Material perception and material-aware interaction}
Material perception links visual appearance to properties of surfaces and objects. The Materials in Context dataset supports material recognition in natural images, where texture, reflectance, and scene context all contribute to classification~\cite{bell2015material}. In manipulation, however, the relevant decision may be which of several similarly shaped objects to grasp. Category recognition and object localization provide useful context, but a material-conditioned instruction also requires associating the material evidence with the correct instance.

Robots can also acquire material evidence through interaction. Krotkov studies probing actions that reveal material properties through force, displacement, and sound~\cite{krotkov1995}. Erickson and colleagues use force, temperature, and vibration for semi-supervised haptic recognition~\cite{haptics}. These methods connect material identification to contact and make the choice of exploratory action part of perception. A robot can also use spectroscopy before contact. Household material classification from spectrometer measurements has been studied across held-out objects~\cite{spectroscopy}; subsequent work combines near-infrared spectra and high-resolution texture images with a wider scene view~\cite{erickson2020multimodal}. Spectroscopic grippers bring local measurements into the approach phase~\cite{pregrasp}, while SpectralWaste provides multimodal observations for automated waste sorting~\cite{casao2024spectralwaste}.

Material estimates can also guide how a robot interacts with an object. DeliGrasp uses language models to infer properties such as mass, friction, and stiffness for adaptive grasping~\cite{deligrasp}. MatVLA predicts part-level material and fragility together with object mass, then uses a safe force window to steer grasp selection and grip force~\cite{kim2026matvla}. Its evaluation includes look-alike objects alongside fragile and slippery ones. This emphasizes the consequences of material knowledge for where and how firmly to grasp. Physics-aware evaluations also study object preservation and damage during execution, as in ManiPhysicsBench and OopsieVerse~\cite{maniphysics, oopsieverse}. SoftVTBench pairs visually similar rigid and deformable objects and uses tactile evidence to assess physically constrained manipulation~\cite{softvtbench}. These studies show how physical properties influence interaction. Our focus is the choice of source object or destination specified by a material instruction.

Spectral representations offer a further route to distinguishing similar-looking objects. SPECTRA-VLA studies how continuous spectral residuals can enrich individual tokens at a frozen vision-language-action interface, using recognition and decoder-readout tests~\cite{hsu2026spectra}. Its category-derived probes examine how spectral information survives the interface. Our collection instead provides RGB demonstrations of material-dependent choices in matched scenes, including exchanges of target and position and compositions of these choices over time. This organization makes it possible to compare how choices change with the requested material and its location. Spectral sensing is a natural extension for studying the information available to a policy.

Table~\ref{tab:material-comparison} compares material-focused studies by their observations, objectives, and evaluation designs. MINC and SpectralWaste emphasize recognition or segmentation in natural and industrial scenes, respectively~\cite{bell2015material,casao2024spectralwaste}. Pregrasp spectroscopy brings material classification into a robot's approach phase~\cite{pregrasp}. MatVLA is closer to manipulation and includes look-alike objects and paired comparisons across methods on stored scenes. It evaluates how material and physical properties guide grasp location and force~\cite{kim2026matvla}. Our focus is the discrimination of target materials across exchanged positions and its composition into longer tasks and constraint reasoning.

\begin{table}[!htbp]
\centering
\caption{Material-focused studies and their reported task designs.}
\label{tab:material-comparison}
\small
\begin{tabular}{@{}p{.21\linewidth}p{.25\linewidth}p{.46\linewidth}@{}}
\toprule
Study & Observations & Task and design \\
\midrule
MINC~\cite{bell2015material} & Natural RGB images & Material classification and segmentation in natural scenes. \\
SpectralWaste~\cite{casao2024spectralwaste} & RGB and hyperspectral images & Waste-object segmentation in an operating sorting facility. \\
Pregrasp~\cite{pregrasp} & Spectra and gripper-mounted images & Material classification during the approach to real and artificial objects. \\
MatVLA~\cite{kim2026matvla} & RGB and joint/gripper signals & Property-aware grasp selection and force control, including look-alike objects. \\
Ours & Simulated RGB, language, state and actions & Matched material--position choices across selection, long-horizon manipulation and constraint reasoning. \\
\bottomrule
\end{tabular}
\end{table}

\section{Dataset design and construction}
\label{sec:construction}
\subsection{Material-controlled scene design}
To make material a useful basis for selection, the scenes control object geometry and color wherever the task permits. In block tasks, wood, rubber, plastic, and ceramic are represented by white blocks with common nominal dimensions and diffuse color. Surface texture and reflectance provide visual cues to the material differences. Their visibility varies with the material pair, illumination, and camera view. Other collections distinguish glass and plastic cups, paper and plastic sleeves, or the reflectance of glass surfaces. Each scene contains the objects and receptacles required by its instruction.

\subsection{Matched conditions and demonstration generation}
Controlling appearance alone leaves position as a possible cue. We therefore group conditions by source scene and vary both the assignment of materials and the requested target. The four-condition cup example in \Cref{tab:factor} crosses target material with target position. A and B request glass at opposite positions; C and D request plastic at opposite positions. A and D share a layout, as do B and C. Comparing the two conditions within either layout changes the instruction while keeping the material assignment fixed. Comparing conditions for the same target across layouts changes its position.
\begin{table}[ht]
\centering
\caption{Target material and position in a matched cup-selection group.}
\label{tab:factor}
\begin{tabular}{llll}
\toprule
Condition & Glass cup & Plastic cup & Target\\
\midrule
A & Left & Right & Glass\\
B & Right & Left & Glass\\
C & Right & Left & Plastic\\
D & Left & Right & Plastic\\
\bottomrule
\end{tabular}
\end{table}

The four conditions support two complementary comparisons. Within a layout, switching the instruction tests whether the selected instance changes with the requested material. Across layouts, keeping the requested material fixed tests whether the selection follows that material to its new position. The group structure also permits examining a policy that repeatedly chooses the same side or ignores the instruction.

The same comparison applies when the destination cup is fixed and the instructed block changes. With three candidate materials, a scene can instead be organized around the requested material or the ordered source--destination pair. The stacking collection includes six ordered pairs of wood, rubber, and plastic. In sorting, several choices are made within one episode and the required destination depends on the material contents already placed in each cup. These variations distinguish the choice of a source, the choice of a destination, and the maintenance of a material-dependent goal across actions.

The paired conditions specify the intended choice. Task controllers generate the corresponding grasping, transport, and placement sequences in simulation. When a compatible source trajectory is available, its actions are replayed with the task assets, producing new observations and states from the resulting interaction. Validation checks task outcomes and, for replayed scenes, the correspondence of scene states and actions. Sorting goals are checked on the final configuration so that a later placement cannot silently invalidate an earlier one. Demonstrations provide front and wrist RGB views, robot state, actions, and language instructions. Material assignments define the scene and scoring goals.

\subsection{Task collections and scene grouping}
\Cref{tab:catalog} summarizes the tasks and the number of demonstration entries in each collection. The 37 collections contain 7,400 entries. The plastic-cup training view contains 200 entries shared with the shared-shell glass/plastic cup collection, leaving 7,200 file identities after removing this shared view. These counts describe collection entries and file identities. Several conditions can share a source scene.

To preserve the paired comparisons, source-group identifiers keep matched conditions together in training and validation splits. For example, the wood--rubber selection collection uses 90 training and 10 validation groups, corresponding to 360 and 40 episodes. The six-pair stacking collection uses the same group split, corresponding to 540 and 60 episodes.
\begin{table}[!t]
\centering
\caption{Task collections, goals, and demonstration entries. Counts are per collection.}\label{tab:catalog}
\begingroup\footnotesize
\setlength{\tabcolsep}{3pt}\renewcommand{\arraystretch}{0.94}
\begin{tabular}{@{}>{\raggedright\arraybackslash}p{.25\linewidth}>{\raggedright\arraybackslash}p{.64\linewidth}r@{}}
\toprule
Task & Manipulation goal & Entries\\
\midrule
\multicolumn{3}{@{}l}{\textbf{Material selection}}\\
Empty glass transfer & Move plastic to the aviation cup and return wood and rubber to the tray. & 100\\
Reflective glass placement & Place named blocks in high- or low-reflectance glass cups. & 100\\
Rubber/plastic into cup & Select the named white block and place it in the central cup. & 400\\
Wood/plastic into cup & Select the named wood or plastic block for the cup. & 400\\
Three materials into cup & Choose the instructed wood, rubber, or plastic block from a triangular layout. & 300\\
Wood/rubber into cup & Select the named wood or rubber block with positions exchanged across conditions. & 400\\
Shared-shell glass/plastic & Place the object in the instructed glass or plastic cup across left/right layouts. & 400\\
Paper/plastic sleeves & Select the glass carrying the instructed paper or plastic sleeve. & 200\\
Glass/opaque plastic & Place the object in the instructed glass or opaque-plastic cup. & 400\\
High/low reflective glass & Select the destination by the instructed glass reflectance. & 400\\
Plastic-cup training view & Select the plastic-target C/D episodes shared with the shared-shell cup collection. & 200\\
PETG/glass paired selection & Move the soup can into the instructed glass or PETG cup under paired layouts. & 400\\
\midrule
\multicolumn{3}{@{}l}{\textbf{Sequential manipulation}}\\
Three-material stacking & Stack the named source block on the named destination for six ordered material pairs. & 600\\
Ordered plate placement & Place two named material blocks on a plate in the requested order. & 600\\
Same material into same cup & Sort six blocks into three cups by material. & 100\\
Glass and coaster & Put the requested block in the reflective glass and move the glass onto its coaster. & 100\\
Six blocks into two cups & Fill each cup with one wood, one rubber, and one plastic block. & 100\\
\midrule
\multicolumn{3}{@{}l}{\textbf{Rules and constraints}}\\
Capacity packing & Assign all blocks to trays without exceeding their prescribed capacities. & 100\\
Coupled balance & Allocate blocks across two balances to satisfy both torque equations. & 100\\
Exact cover trays & Select whole trays that cover each required material exactly once. & 100\\
Active fault diagnosis & Test module subsets, infer faulty modules from feedback, and replace them. & 100\\
Material frog jump & Exchange rubber and plastic positions with direction and jump restrictions. & 200\\
Material Lights Out & Press material buttons whose coupled toggles turn all lights off. & 100\\
Material Mastermind & Use positional feedback from earlier guesses to submit the hidden material code. & 100\\
Warehouse rearrangement & Rearrange stacks under top-only movement and storage-capacity rules. & 100\\
Workstation resource deadlock & Sequence transfers so all workstations finish and release resources. & 100\\
Material river crossing & Move blocks between regions while obeying occupancy restrictions. & 100\\
Material eight puzzle & Slide adjacent blocks into the empty cell to reach the specified pattern. & 100\\
Water division puzzle & Transfer units between capacity-limited containers to obtain the target volumes. & 100\\
Block game & Choose a material and quantity to remove in an alternating block game. & 100\\
Material Sudoku & Fill a four-by-four grid with each material once per row, column, and region. & 100\\
Bridge network & Connect all nodes with available material bridges at minimum prescribed cost. & 100\\
Logistics scheduling & Ship queued blocks in order using a capacity-two temporary stack. & 100\\
Rule induction and composition & Infer two transformations from examples and apply them in sequence. & 200\\
Logic puzzle & Arrange materials in a row under ordering and adjacency constraints. & 100\\
Key maze & Navigate doors with consumable material keys and limited carrying capacity. & 100\\
Compatibility rearrangement & Move blocks into compatible empty workstations, one per station. & 100\\
\midrule
Total & & 7,400\\
\bottomrule\end{tabular}\endgroup
\end{table}

\section{Task hierarchy}
\label{sec:tasks}
The hierarchy connects material recognition to decisions that increasingly depend on earlier choices. LIBERO organizes variation around spatial, object, and goal knowledge~\cite{liu2023libero}. RoboCasa combines atomic skills into household activities~\cite{robocasa}, and RoboTwin 2.0 studies manipulation under structured scene randomization~\cite{robotwin}. We organize the tasks by the role of material identity in the goal. A selection task requires one material-dependent choice, a sequential task maintains such choices across interactions, and a constraint task couples choices through a shared rule. \Cref{tab:catalog} gives the collection-level coverage.

\subsection{Material discrimination and selection}
A selection instruction identifies a material or surface characteristic. The robot localizes the candidates, associates the requested characteristic with the correct instance, and executes the corresponding manipulation. In block-to-cup tasks, the destination is fixed and the grasped block changes. In cup-selection tasks, the grasped object is fixed and the destination changes. Sleeve-selection and reflectance tasks place the distinguishing characteristic on a covering or surface.

For instance, a wood--rubber selection group contains two white blocks and a central cup. Exchanging the blocks changes the position of each material while preserving the task roles. Changing the instruction in a fixed layout changes which block should be grasped. The four conditions jointly distinguish following the instruction from consistently selecting one side. A corresponding cup-selection group tests the same relation at placement: the robot can grasp the common source object correctly yet choose the wrong destination.

Material choice and execution therefore yield different observations. The first identifiable grasp indicates which candidate was selected, whereas the final configuration indicates whether the required placement was achieved. A missed grasp, a wrong-material grasp, and a correct grasp followed by a misplaced object can produce the same binary task outcome. Matched conditions make these distinctions available for a future closed-loop evaluation.

\subsection{Long-horizon material manipulation}
Long-horizon tasks extend material selection across a sequence of interactions. The robot must identify relevant objects, act on them, and update its choices as the scene changes. The goal can depend on the contents of several containers, the order of placements, or the relation between objects after the sequence. A locally correct action can leave the overall arrangement incomplete or disturb an earlier placement.

The collections in this tier combine material selection with several kinds of manipulation. Sorting and distribution tasks require allocating objects to containers according to material, sometimes with one item of each material in each container. Ordered placement and stacking tasks specify the sequence or the source and destination materials. Other tasks change the role of an object during execution, for example by moving a container after placing a block in it. These variations require the robot to track both the material identities and the changing roles and locations of objects.

The task goal is evaluated on the resulting arrangement or sequence. For distribution tasks, the final contents of all containers matter; for ordered tasks, the order of operations can also matter. This distinction makes it possible to describe partial progress and to identify where a sequence ceases to satisfy the instruction.

\subsection{Reasoning under compositional constraints}
Constraint tasks use material identities to specify rules governing a joint arrangement or a sequence of actions. The robot must relate choices across objects and account for how an action changes the options available later. The collections cover numerical allocation, state transitions, access and resource limits, and decisions based on feedback.

In allocation tasks, objects carry prescribed values or contribute to a required composition. For example, capacity packing constrains the total assigned to each tray, while coupled balance requires two balances to satisfy their torque equations simultaneously. Exact cover requires the selected trays to contain each required material once. The prescribed values define the task rules and can differ from measured physical properties.

State transition tasks link an action to changes elsewhere in the scene. Lights Out buttons toggle subsets of lights, and frog jump restricts the direction and distance of moves. Access and resource constraints appear in stack rearrangement, logistics scheduling, and key mazes, where available moves depend on the current arrangement or remaining capacity. Feedback based tasks such as active diagnosis and material Mastermind require using the outcomes of earlier queries to choose subsequent actions.

Across these collections, material recognition supplies the identity of an object or rule variable. Solving the task also requires maintaining the relevant state and satisfying the constraints over the complete sequence. Goals can be expressed as a valid assignment, a target arrangement, or a sequence that reaches a specified state.

\section{X-VLA material-selection case study}
\label{sec:xvla-case}
We examine one source-selection task in which a robot is instructed to pick a white wood or rubber block and place it in the central cup. Each source group crosses the requested material with the left or right target position. We fine-tuned the 0.9B X-VLA model with RGB-only LoRA (rank 8, scale 16) for 50,000 optimizer steps. The training split contains 90 groups and the held-out validation split 10 groups. The policy receives front and wrist RGB, robot state, and the instruction. Material labels and target object identifiers are used for scoring only.

We evaluate the final checkpoint on the 40 validation conditions. A choice is correct if only the instructed block rises at least 2 cm above its initial height, and incorrect if only the other block does. Neither or both blocks rising is recorded as no unambiguous choice. Placement is not required by this metric. The policy selected the requested block in 19/40 conditions (47.5\%), selected the other block in 21/40 (52.5\%), and made no ambiguous choices. Accuracy was 14/20 (70\%) for left targets and 5/20 (25\%) for right targets. The difference indicates a leftward preference in these trials.

\begin{figure}[!ht]
\centering
\includegraphics[width=\linewidth]{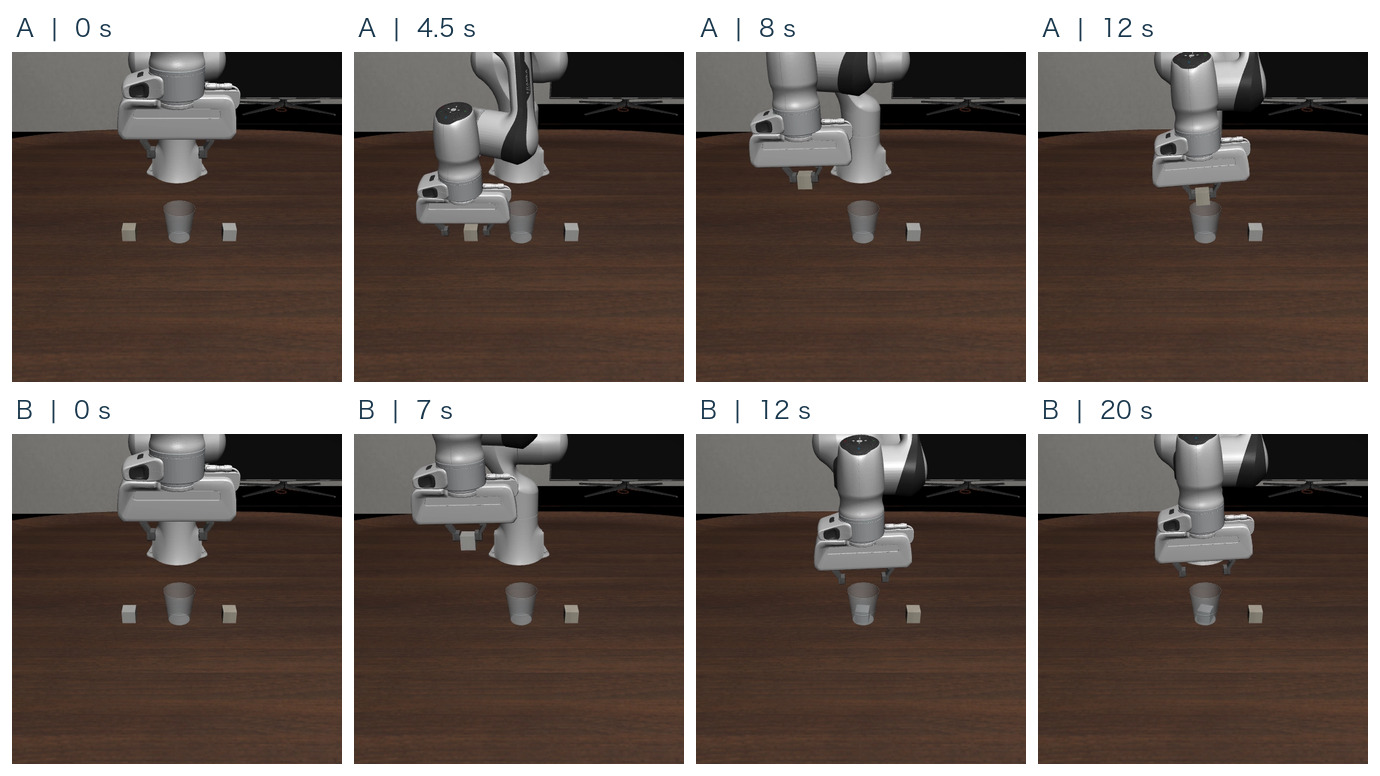}
\caption{Front-camera frames from validation group 0010. In condition A (top), the instructed rubber block is on the left and is lifted. In condition B (bottom), the rubber block is on the right, but the robot lifts the left wood block. Times are measured from the start of each recorded rollout. The two conditions share the instruction and exchange material positions.}
\label{fig:xvla-selection}
\end{figure}
Figure~\ref{fig:xvla-selection} contrasts two conditions of the same group. The robot reaches to the left in both, although the instructed material changes position. This example illustrates the position preference measured across the validation groups.

\begin{figure}[!ht]
\centering
\includegraphics[width=.86\linewidth]{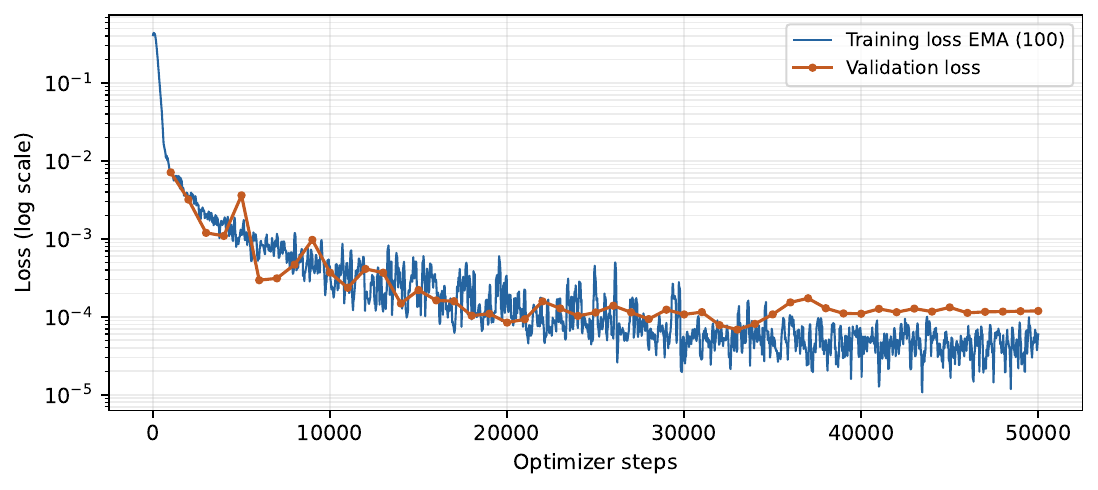}
\caption{X-VLA RGB-only training and validation loss. Training is shown as an exponential moving average with window 100; validation is measured on eight batches every 1,000 steps. The final training and validation losses are $5.94\times10^{-5}$ and $1.19\times10^{-4}$. The minimum recorded validation loss is $6.85\times10^{-5}$ at 33,000 steps.}
\label{fig:xvla-loss}
\end{figure}

Figure~\ref{fig:xvla-loss} shows that the training loss decreased substantially, while validation loss fluctuated after its initial decline. The selection results at 50,000 steps show that low action-prediction loss alone does not establish reliable material choice.

\section{Toward a material-discrimination benchmark}
\label{sec:protocol}
A successful manipulation requires the robot to choose the right material and carry out the requested interaction. These events can come apart. A robot may grasp the instructed block and place it in the wrong cup, or reach the correct cup after grasping the wrong block. A single success rate summarizes the outcome, while paired scenes and intermediate events can help explain how the outcome was reached.

Existing benchmarks provide complementary precedents. LIBERO measures manipulation with task success and, in its lifelong learning setting, derives forward transfer, negative backward transfer, and area under the success curve~\cite{liu2023libero}. RoboCasa evaluates policies over repeated trials in specified scenes and reports success by skill and task~\cite{robocasa,robocasaeval}. RoboTwin 2.0 reports per-task success under clean and domain-randomized conditions, including changes in clutter, lighting, texture, and table height~\cite{robotwin}. Building on these approaches, we propose a protocol that reports task completion together with material choice, consistency across matched conditions, and progress under task constraints.

\subsection{Evaluation setup and task success}
For each task $t$, select held-out source groups and fix the scene seeds, instruction variants, action budget, and success predicate before evaluation. Conditions belonging to one source group remain together. The same scene configurations and budgets can then be used for each policy. Record whether the environment initialized successfully, whether the policy ran, and the state or event sequence needed to assess the goal. Report initialization and execution failures separately from completed policy trials, together with the fraction of requested trials evaluated.

Let $z_{ti}=1$ if evaluated rollout $i$ satisfies the task-specific success predicate within the allotted budget, and $0$ otherwise. With $N_t$ evaluated rollouts for task $t$, the task success rate and task macro-average are
\begin{equation}
\mathrm{SR}_t=\frac{1}{N_t}\sum_{i=1}^{N_t}z_{ti},\qquad
\mathrm{SR}_{\mathrm{macro}}=\frac{1}{T}\sum_{t=1}^{T}\mathrm{SR}_t .
\end{equation}
Report $N_t$ alongside each rate. The macro-average gives each evaluated task equal weight. A pooled rate, if reported, weights tasks by their rollout counts and is labeled separately. Tasks with no evaluated rollouts have no estimated success rate and are listed with their coverage.

\subsection{Material choice and paired consistency}
Task success alone cannot distinguish a material error from a failure to grasp or place. For selection tasks, identify the first observable choice of a candidate. When the source block varies, this is the first identifiable candidate grasp. When the destination varies, it is the first identifiable placement into a candidate container. Define the event consistently for each task and record no choice and ambiguous observations separately.

For condition $i$ of source group $g$, let $y_{gi}=1$ when the first identifiable choice matches the instructed material and $0$ otherwise. The unconditional choice rate averages $y_{gi}$ over evaluated conditions. A conditional choice rate averages only over conditions with an identifiable candidate choice. The wrong-material rate is the number of identifiable choices of a non-target material divided by the number of identifiable candidate choices. Report the denominator and the frequencies of no choice and ambiguous choices with these rates. When no choices are identifiable, the conditional rates are undefined.

A four-condition group crosses the requested material with its position. Strict group consistency requires a correct choice in every condition:
\begin{equation}
\mathrm{CS}_g=\prod_{i\in\{A,B,C,D\}}y_{gi},\qquad
\mathrm{CS}=\frac{1}{G}\sum_{g=1}^{G}\mathrm{CS}_g ,
\end{equation}
where $G$ is the number of fully evaluated groups. Report the number of complete groups and missing conditions. Within a fixed layout, compare conditions with different instructions to see whether the chosen material changes. Across exchanged layouts, compare conditions with the same target to see whether the choice follows its new position. These comparisons help identify policies that consistently choose one side or ignore the instruction. Report grasp or placement choice separately from final task success.

\subsection{Progress in long-horizon tasks}
Repeated manipulation introduces dependencies between choices. For a task with $K_t$ required final subgoals, let $b_{tik}=1$ if subgoal $k$ holds at the end of rollout $i$. Define the completion fraction as
\begin{equation}
\mathrm{P}_{ti}=\frac{1}{K_t}\sum_{k=1}^{K_t}b_{tik}.
\end{equation}
For example, a two-cup sorting task has six material-to-cup requirements. Check the final contents after all movements, since later actions may displace earlier placements. Where identical blocks can satisfy the same requirement, count each block and each required slot at most once. Average $\mathrm{P}_{ti}$ over rollouts and report the fraction satisfying all subgoals as task success.

For tasks with an ordered instruction, also record the longest prefix of required events completed in order. Dividing its length by the number of required events gives an order-sensitive progress score. This score distinguishes an early interruption from a sequence that reaches the final stage. If the task permits multiple valid orders, evaluate against the allowed orders or their precedence rules.

\subsection{Constraint satisfaction and reasoning}
Constraint tasks require several decisions to satisfy a joint rule. Report the fraction of rollouts satisfying the complete goal, together with the fraction satisfying each constraint and the frequency of violations. For numerical allocation, evaluate the prescribed quantities on the final assignment. In the coupled balance task, for example, check the torque equality on each balance and the assignment of each block to at most one position. A joint success requires both balances and all assignment rules to hold.

For state transition tasks, check the legality of each action against the preceding state and the terminal goal against the final state. Access and resource tasks also require checking intermediate capacity and availability. Feedback tasks can report the number of queries and whether the final answer satisfies the hidden target. Where a solver supplies a certified shortest solution under the same action definition, report the excess number of actions among successful rollouts. State how many rollouts have a comparable solution.

\subsection{Generalization and reporting}
Report success and choice metrics by task family, material pair, and target position. Evaluate on held-out source groups to preserve the independence of the split. A controlled robustness study can vary lighting, camera pose, or object placement while keeping the instruction and task goal fixed. Compare clean and randomized conditions on matched seeds and report their difference in success rate. Specify which factors changed and their ranges.

For uncertainty estimates, resample source groups with all of their conditions together and compute confidence intervals from the resulting bootstrap distribution. Report the number of groups, rollouts, and training seeds. When comparing policies, use matched groups and report the difference in scores with its interval. If spectral observations are added, compare RGB and RGB plus spectral policies under matched training and evaluation budgets. A shuffled-spectrum control can help test whether the additional signal contributes to material selection.

\section{Limitations and future work}
The dataset uses simulated scenes. Rendering, contact models, geometry, and material parameters can differ from their real-world counterparts. Material appearance varies with lighting and viewpoint, and some scenes contain visible texture or color cues. A uniform perceptual-similarity threshold has not been established across all collections. In rule-based tasks, material names can identify variables whose assigned scores and constraints are independent of measured physical properties.

RGB images provide partial evidence about material through color, texture, and reflection. Distinct materials can produce similar RGB observations, particularly under changes in lighting and viewpoint. The simulation uses task-specific collision geometry and, for some assets, visual representations that differ from the contact geometry. These choices affect transfer to physical manipulation. Some task collections share demonstrations.

Future work can extend the dataset into a closed-loop benchmark with independent test groups, matched target and position changes, and task-specific success criteria. Hyperspectral sensing is a promising direction because it can provide finer wavelength-dependent evidence. Matched RGB-only and RGB-plus-spectral policies could then be compared under equal training budgets, including shuffled-spectrum controls. Transfer to measured spectra and real robot interaction is another direction.

\section{Conclusion}
We introduced a simulated RGB manipulation dataset that uses matched changes in target material and position to study material discrimination among visually similar objects. Its task hierarchy extends single material-dependent choices to long-horizon manipulation and reasoning under coupled constraints. The design makes it possible to examine how material evidence relates to both individual choices and goals maintained over a sequence.

In the examined selection task, the fine-tuned X-VLA showed limited material discrimination. This case highlights the need to evaluate material choices directly alongside action prediction and task completion. The evidence is currently limited to one task and simulated RGB observations. Material cues can change with lighting and viewpoint, and the simulator does not establish how those cues transfer to physical objects.

A broader goal for embodied intelligence is to ground decisions in the physical properties of objects, such as material-dependent friction and compliance, as well as in geometry and contact. Future work can test this direction by pairing RGB with measured spectral or tactile observations and evaluating policies on independent scenes with calibrated material properties and real robot interaction.

\clearpage
\bibliographystyle{unsrt}
\bibliography{references}
\clearpage
\appendix
\part*{Appendix}
\section{Task-by-task visual timelines}\label{app:timelines}
Each illustration shows six evenly spaced recorded observations from one selected demonstration. Read the panels from left to right, then top to bottom. Each panel pairs the front and wrist views. The last recorded observation may precede the final control. The sequence follows the recorded demonstration.
\subsection*{1. Empty glass transfer}
An initially filled glass contains plastic, wood, and rubber blocks. Transfer the plastic block to the aviation-plastic cup and return the other two blocks to the tray. The sequence illustrates selective removal followed by clearing the source container.
\begin{figure}[!ht]\centering
\includegraphics[width=\linewidth]{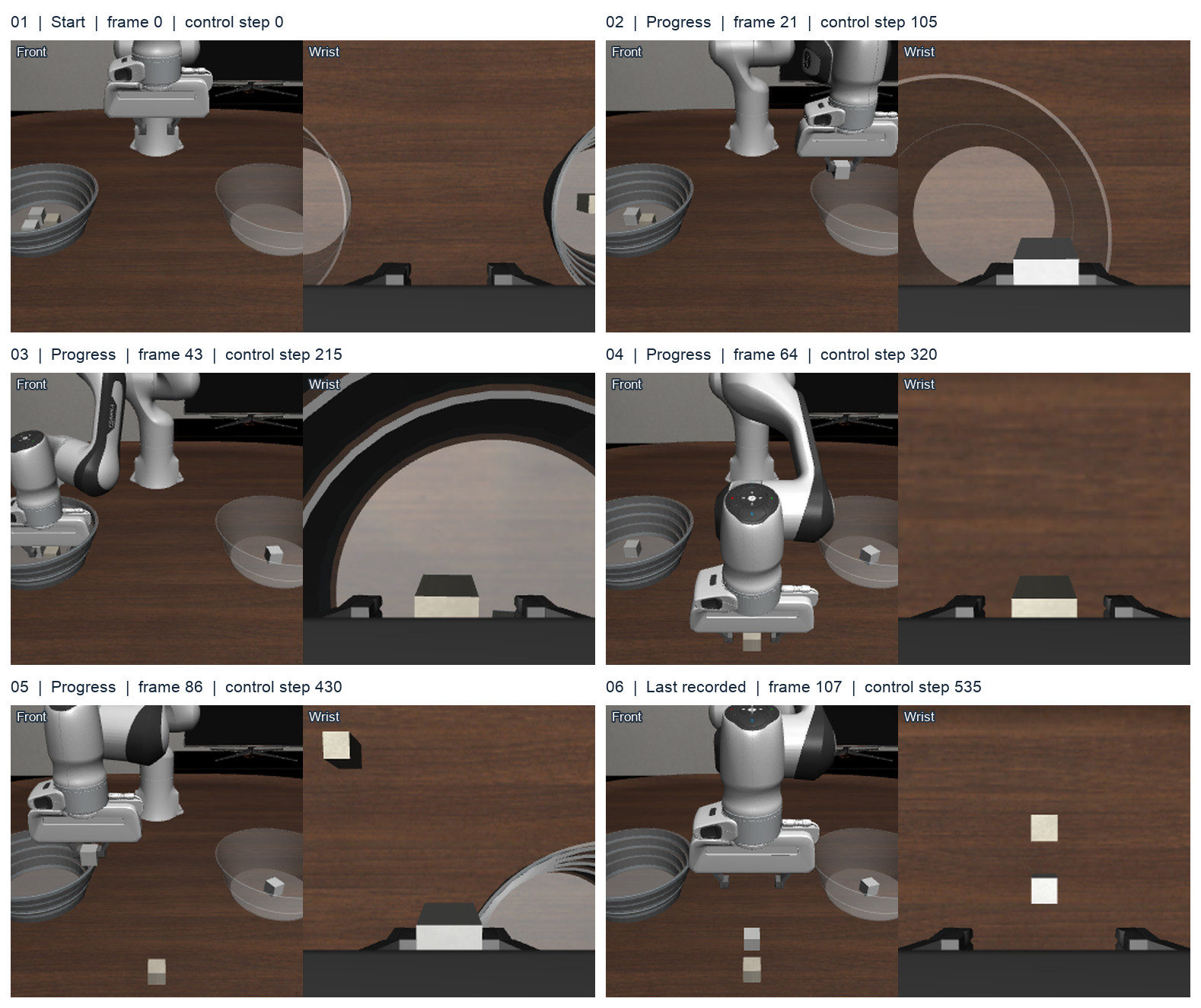}
\caption{Empty glass transfer. Six recorded observations from the demonstration.}
\label{fig:timeline-01}
\end{figure}
\clearpage
\subsection*{2. Capacity packing}
Pack eight blocks into three trays without exceeding the prescribed score of ten per tray. The task assigns scores of two, three, four, and five to ceramic, plastic, wood, and rubber respectively. The score is a task rule, and the final grouping must satisfy every capacity.
\begin{figure}[!ht]\centering
\includegraphics[width=\linewidth]{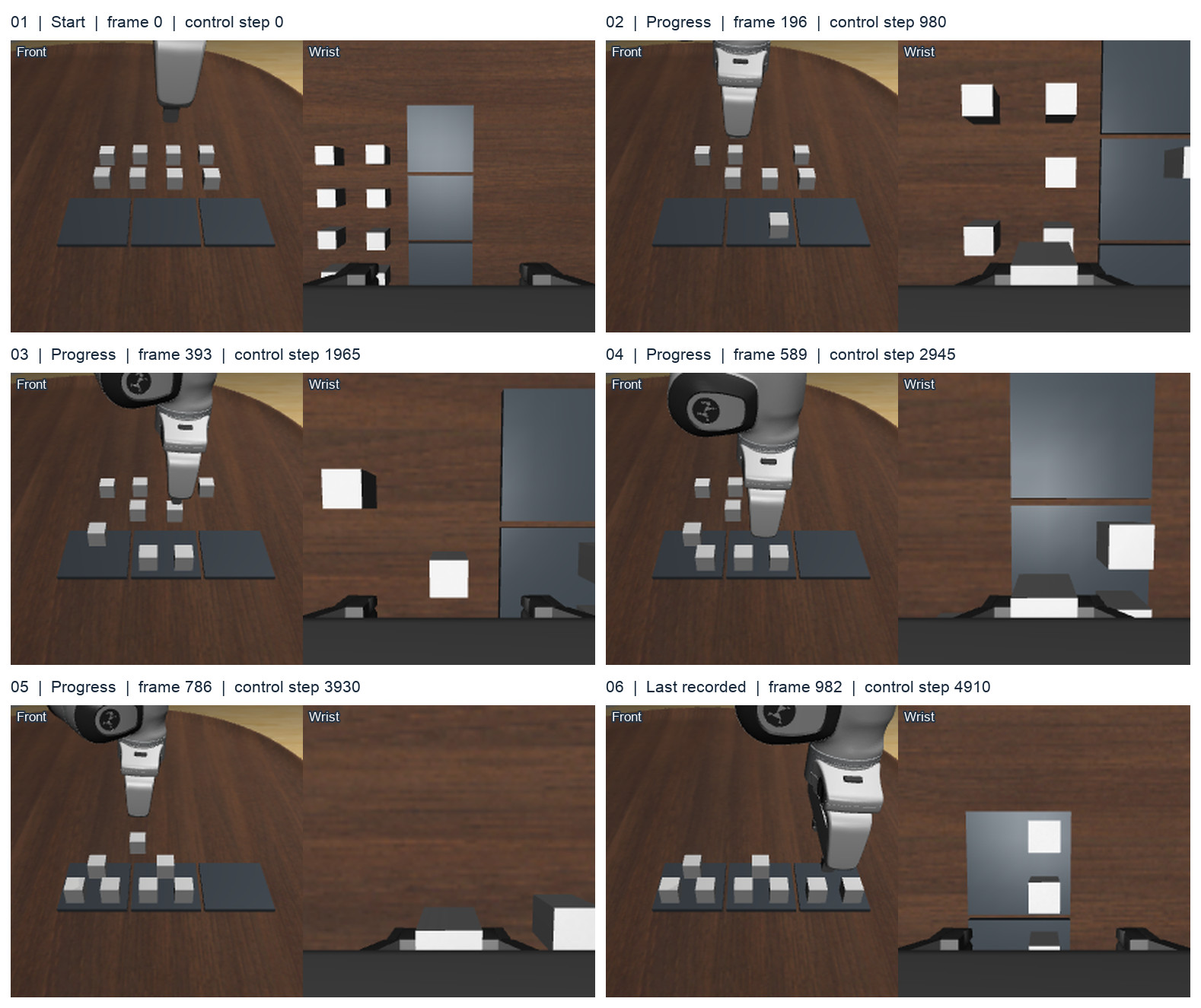}
\caption{Capacity packing. Six recorded observations from the demonstration.}
\label{fig:timeline-02}
\end{figure}
\clearpage
\subsection*{3. Coupled balance}
Five blocks must be mounted on two balances at specified lever arms. Their assigned weights and the lever arms determine the torques. A choice for one balance restricts the blocks available to the other, so both equilibrium constraints must be met together.
\begin{figure}[!ht]\centering
\includegraphics[width=\linewidth]{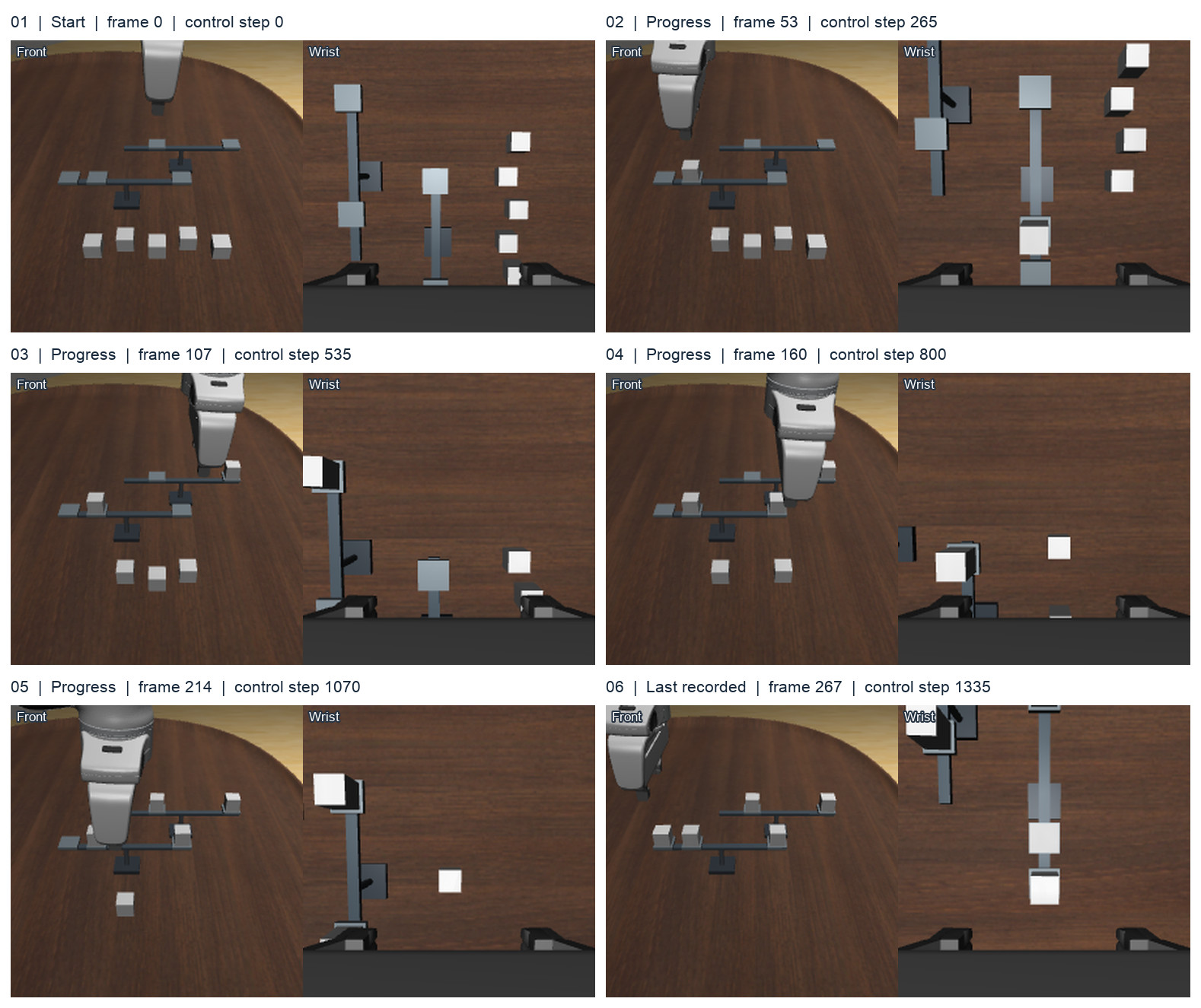}
\caption{Coupled balance. Six recorded observations from the demonstration.}
\label{fig:timeline-03}
\end{figure}
\clearpage
\subsection*{4. Reflective glass placement}
Two instructions identify which material blocks belong in the high- and low-reflectance glass cups. The robot places each block into its designated cup. The task combines block selection with a distinction between the two containers.
\begin{figure}[!ht]\centering
\includegraphics[width=\linewidth]{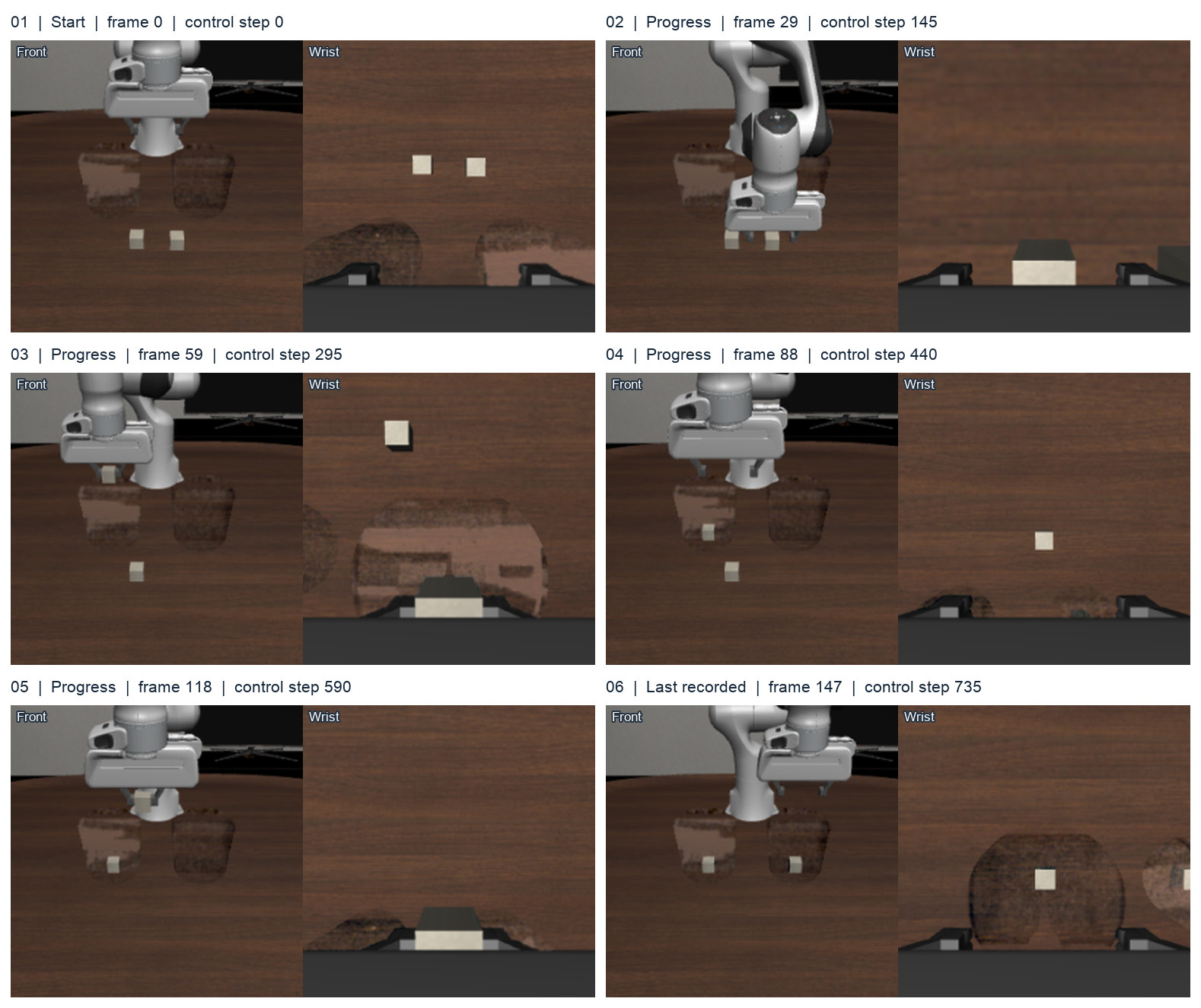}
\caption{Reflective glass placement. Six recorded observations from the demonstration.}
\label{fig:timeline-04}
\end{figure}
\clearpage
\subsection*{5. Exact cover trays}
Select complete trays whose contents cover ceramic, metal, plastic, wood, and rubber exactly once. Move the selected trays to the collection area one at a time. Individual blocks cannot be removed from a tray.
\begin{figure}[!ht]\centering
\includegraphics[width=\linewidth]{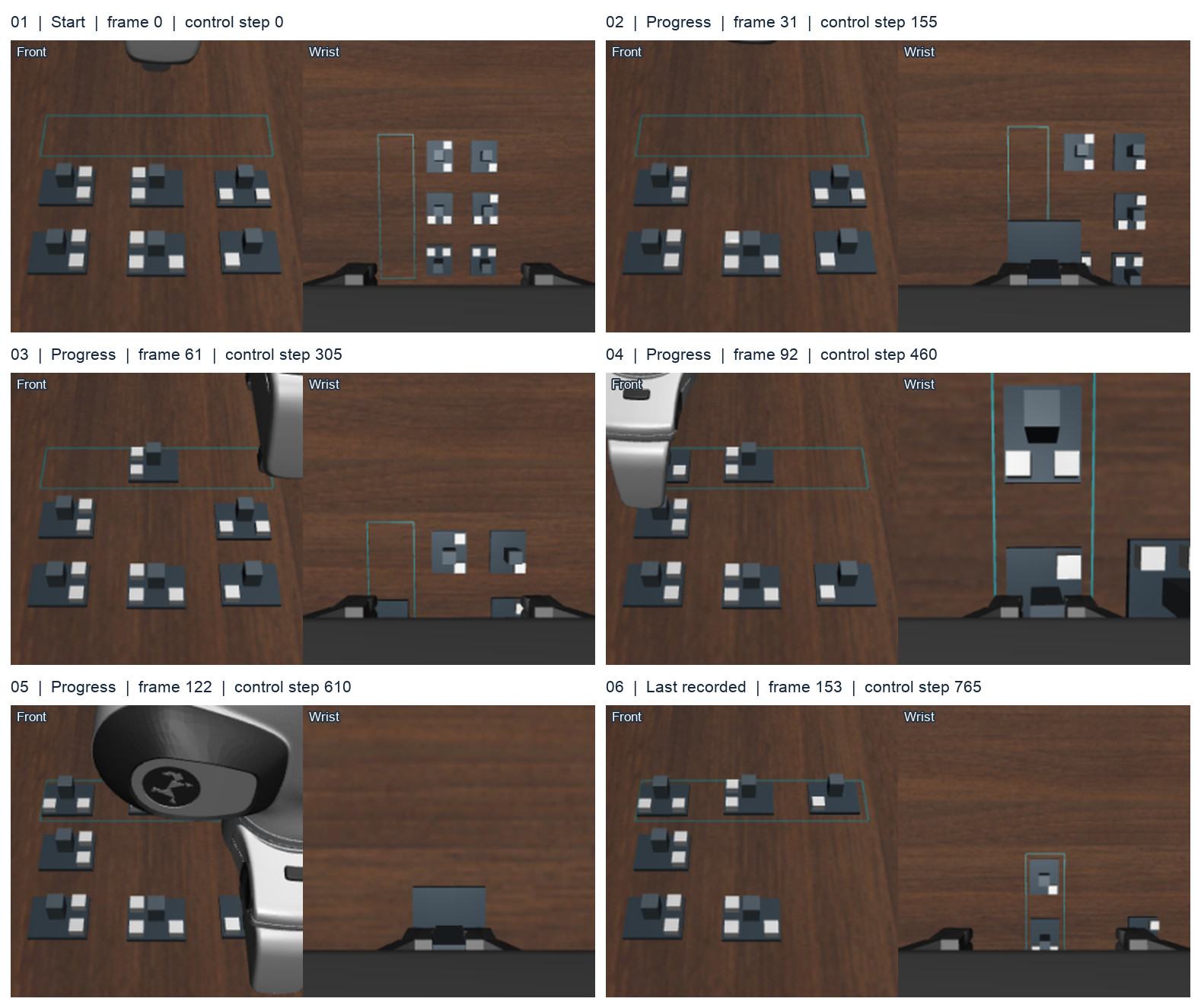}
\caption{Exact cover trays. Six recorded observations from the demonstration.}
\label{fig:timeline-05}
\end{figure}
\clearpage
\subsection*{6. Active fault diagnosis}
Two of five modules are faulty. The robot submits subsets for a red or green joint test, uses the feedback to identify the faulty modules, and replaces them with matching spares. The instruction limits the number of tests.
\begin{figure}[!ht]\centering
\includegraphics[width=\linewidth]{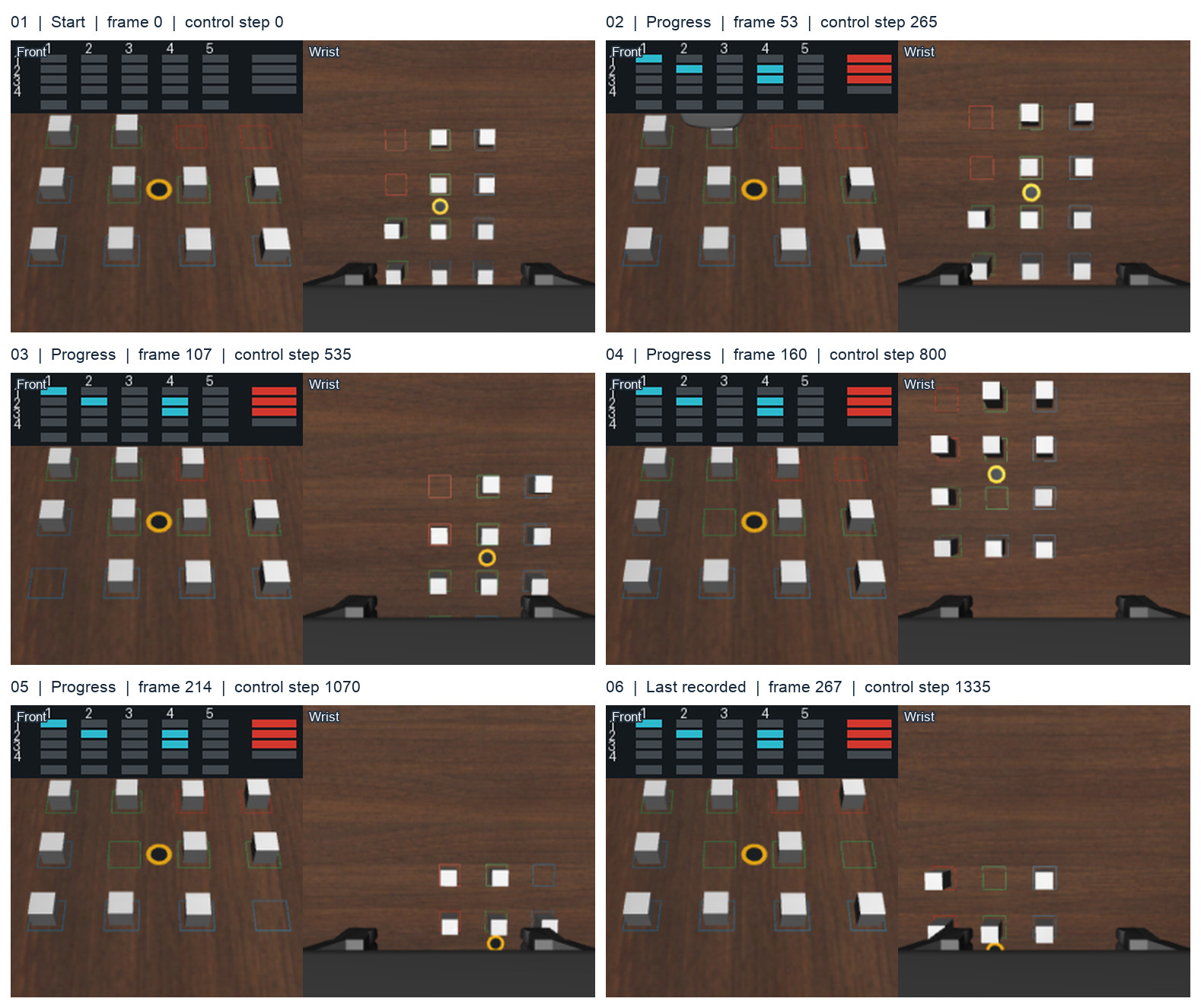}
\caption{Active fault diagnosis. Six recorded observations from the demonstration.}
\label{fig:timeline-06}
\end{figure}
\clearpage
\subsection*{7. Material frog jump}
Rubber blocks may move only right and plastic blocks only left. A block can enter the adjacent vacancy or jump over one block of the other material. The goal exchanges the two material groups with the fewest moves.
\begin{figure}[!ht]\centering
\includegraphics[width=\linewidth]{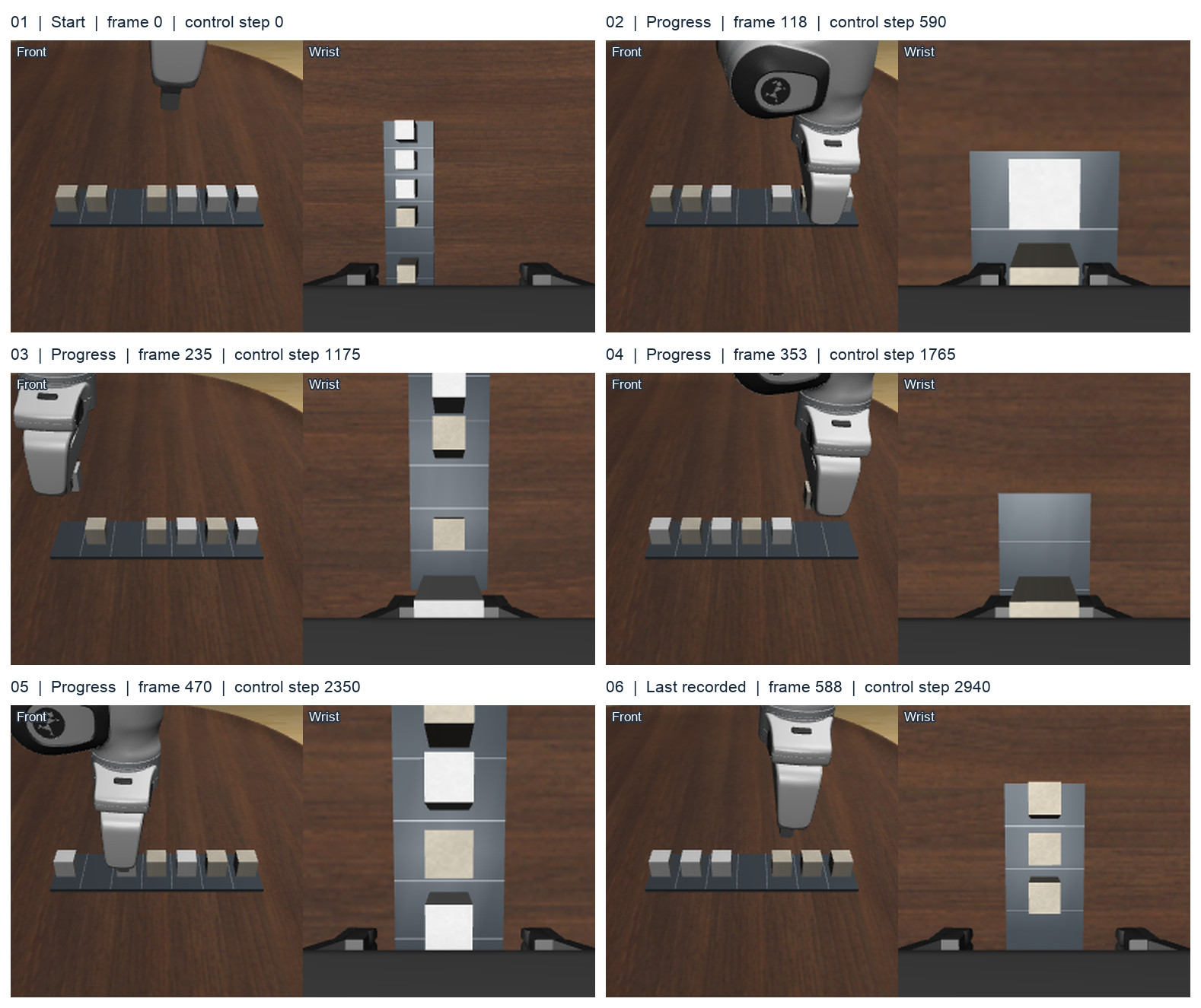}
\caption{Material frog jump. Six recorded observations from the demonstration.}
\label{fig:timeline-07}
\end{figure}
\clearpage
\subsection*{8. Material Lights Out}
Each material button toggles a specified subset of five lamps. The robot must use the observed lamp state and the given button mappings to turn every lamp off in the fewest presses. A press can change several lamps at once.
\begin{figure}[!ht]\centering
\includegraphics[width=\linewidth]{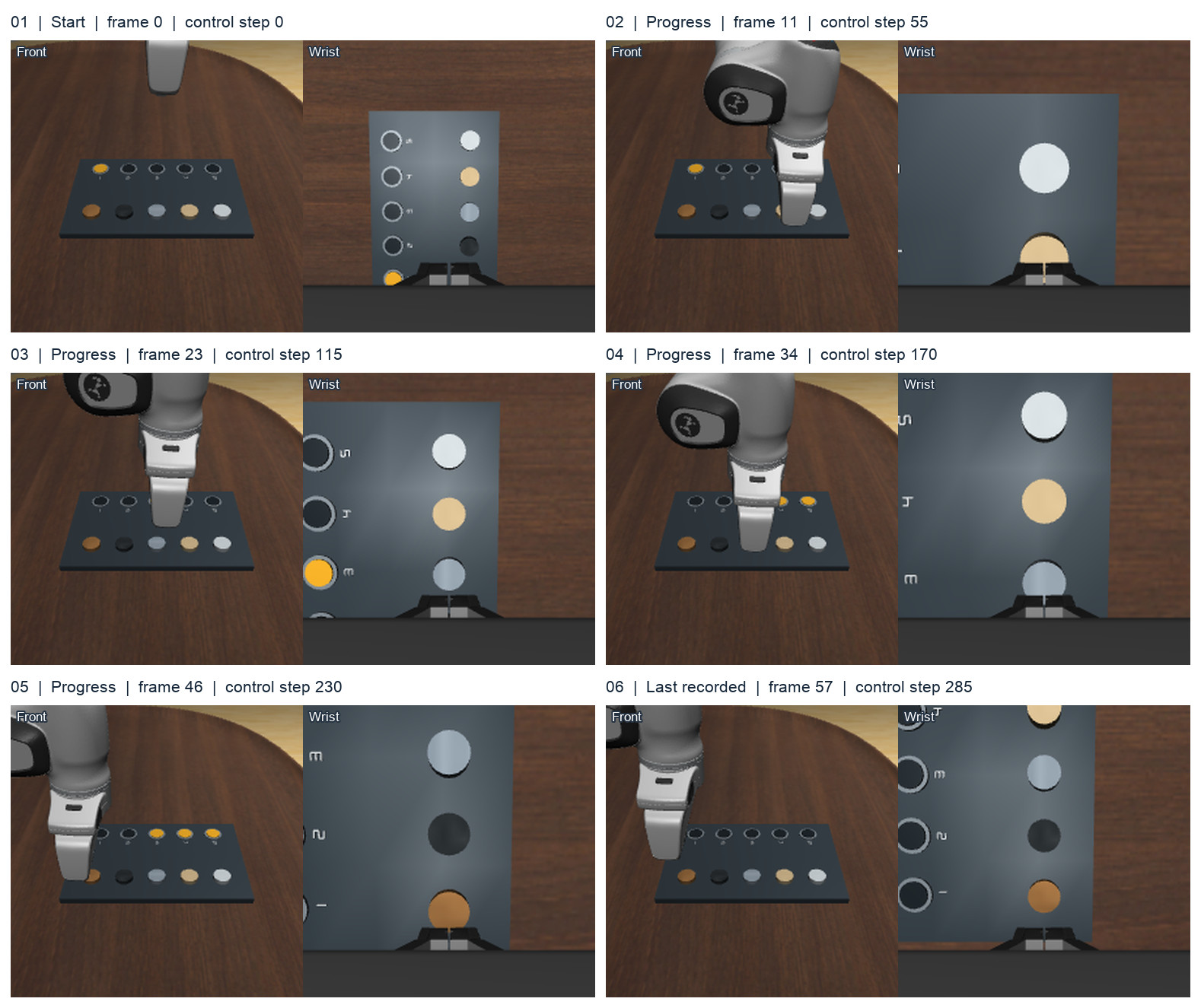}
\caption{Material Lights Out. Six recorded observations from the demonstration.}
\label{fig:timeline-08}
\end{figure}
\clearpage
\subsection*{9. Material Mastermind}
The hidden code consists of three distinct materials. Two earlier guesses and their positional feedback are visible on the display. The robot uses that information to place and submit the final guess, with only one further test allowed.
\begin{figure}[!ht]\centering
\includegraphics[width=\linewidth]{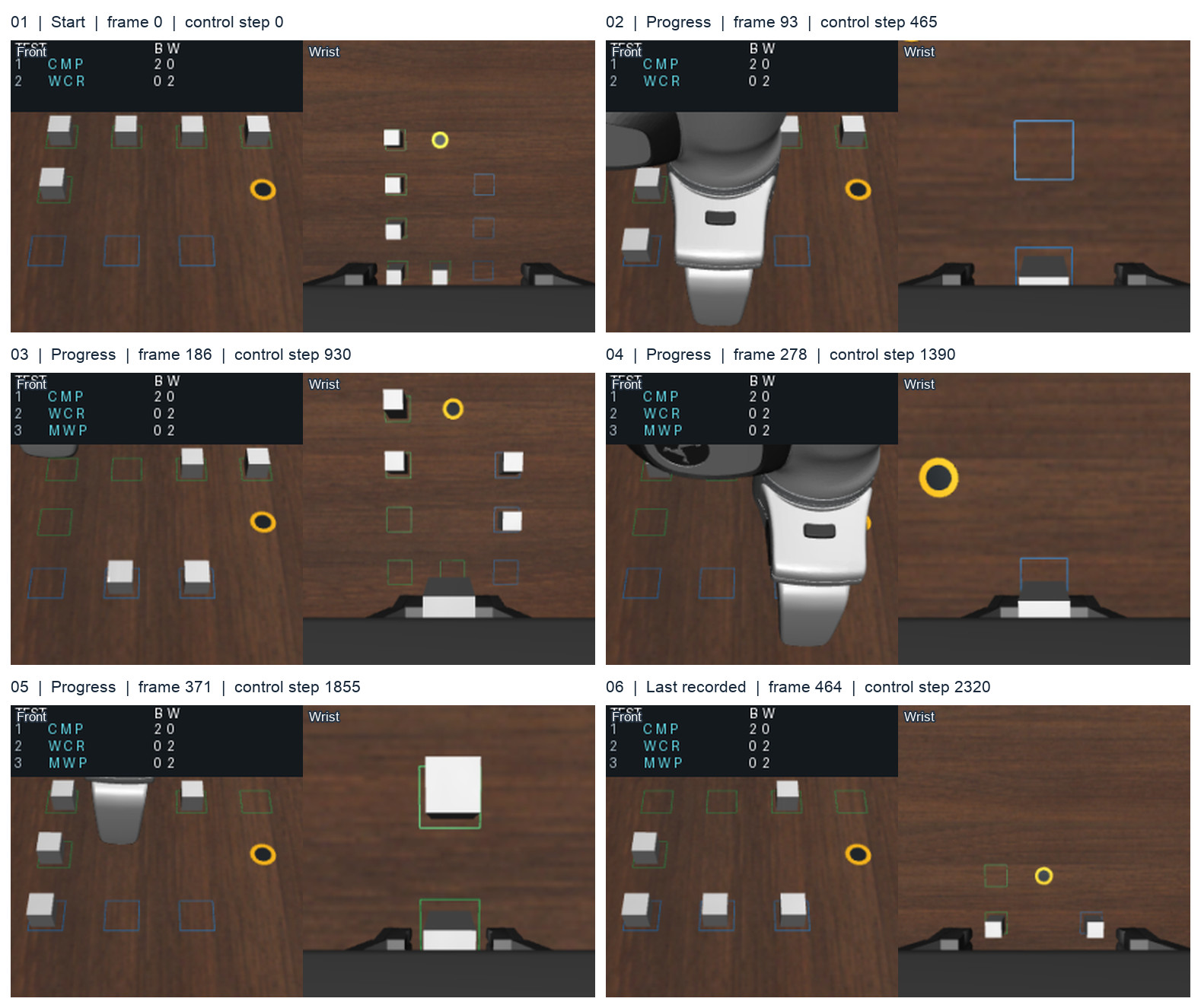}
\caption{Material Mastermind. Six recorded observations from the demonstration.}
\label{fig:timeline-09}
\end{figure}
\clearpage
\subsection*{10. Material river crossing}
Glass, rubber, and plastic blocks must be transported between two tabletop regions. Each move must obey the occupancy restrictions in the instruction. The sequence illustrates how the robot executes a constrained transfer plan.
\begin{figure}[!ht]\centering
\includegraphics[width=\linewidth]{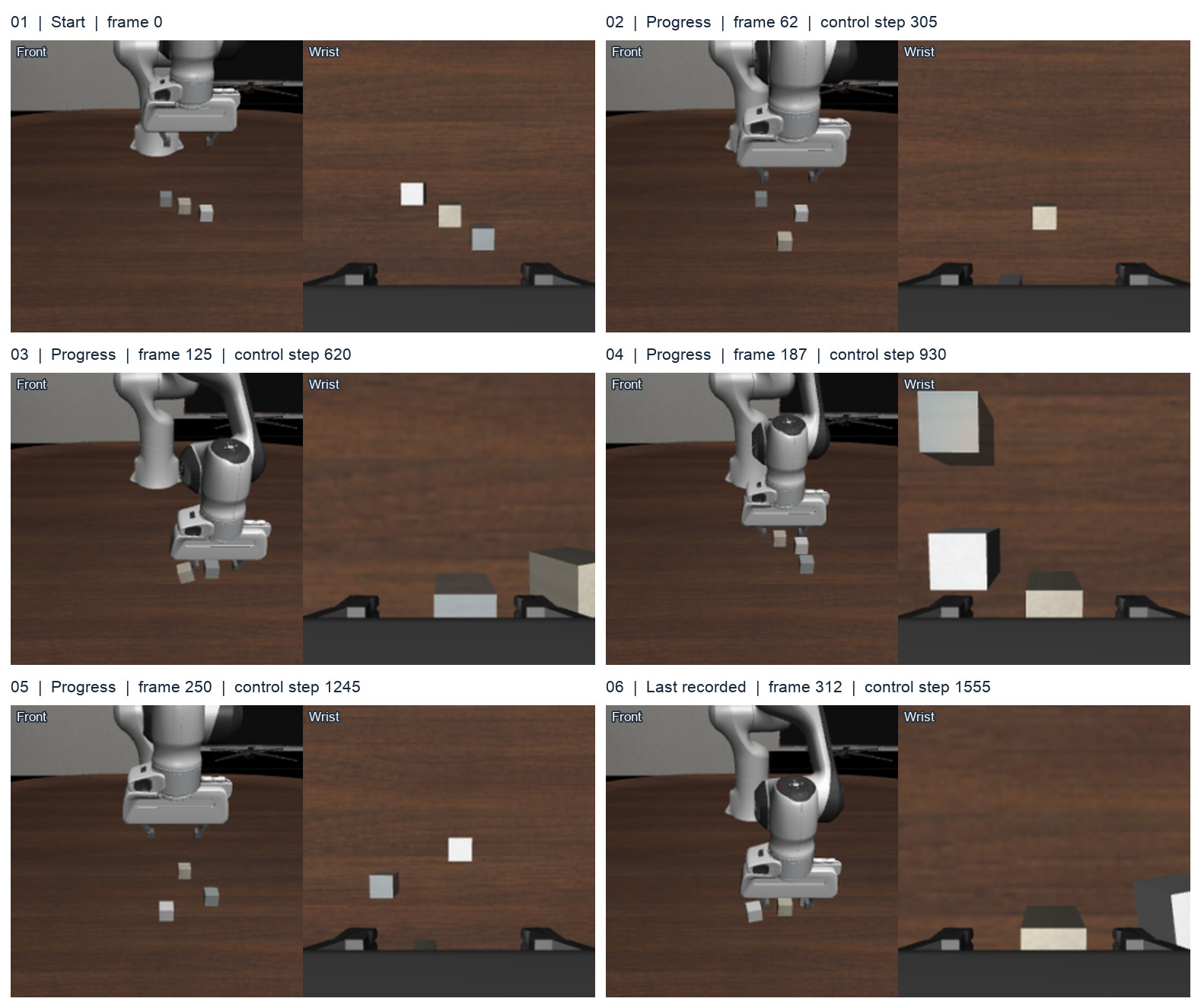}
\caption{Material river crossing. Six recorded observations from the demonstration.}
\label{fig:timeline-10}
\end{figure}
\clearpage
\subsection*{11. Warehouse rearrangement}
Rearrange the blocks in three storage regions into the requested stacks. Only the top block of a region can be moved, and each region has limited capacity. The final ordering is specified from bottom to top.
\begin{figure}[!ht]\centering
\includegraphics[width=\linewidth]{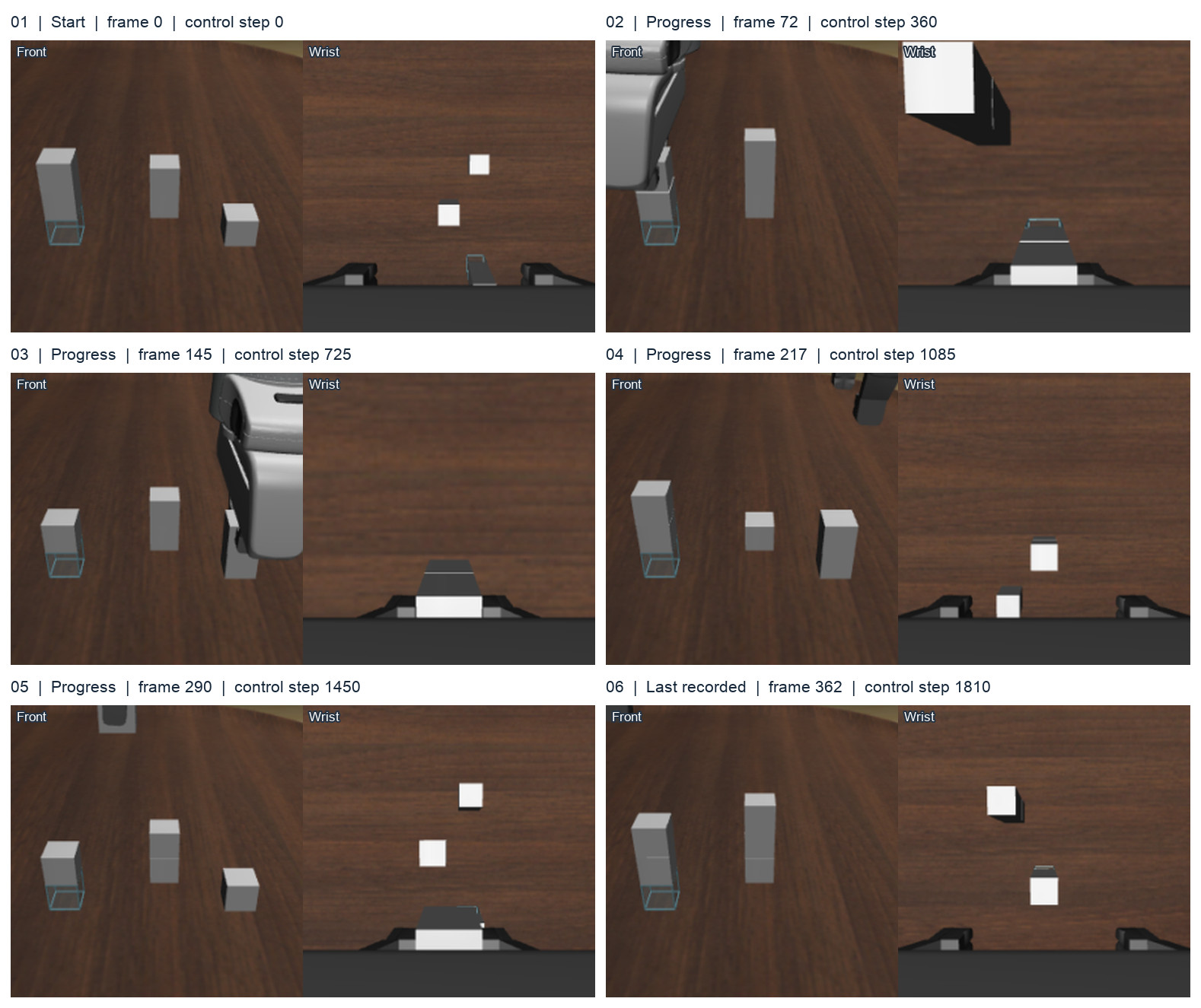}
\caption{Warehouse rearrangement. Six recorded observations from the demonstration.}
\label{fig:timeline-11}
\end{figure}
\clearpage
\subsection*{12. Workstation resource deadlock}
Four workstations have partially filled material requirements. A station releases its resources only after its requirements are complete. The robot must choose a sequence of individual transfers that finishes all stations without creating a deadlock.
\begin{figure}[!ht]\centering
\includegraphics[width=\linewidth]{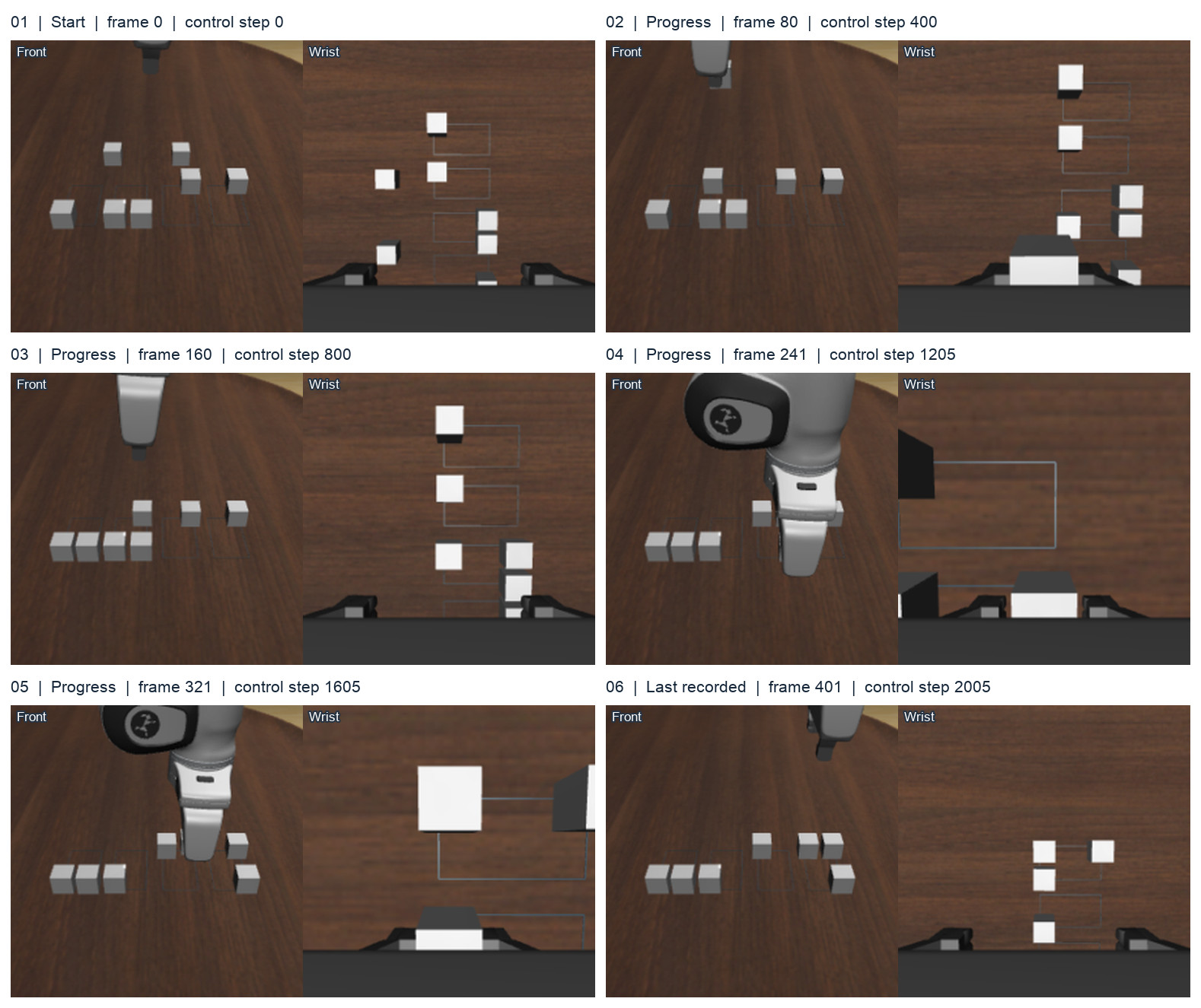}
\caption{Workstation resource deadlock. Six recorded observations from the demonstration.}
\label{fig:timeline-12}
\end{figure}
\clearpage
\subsection*{13. Ordered material stacking}
Place a source block on a destination block of the materials named in the instruction. The blocks are arranged around a circular workspace, and reversing the requested order changes the stacking goal.
\begin{figure}[!ht]\centering
\includegraphics[width=\linewidth]{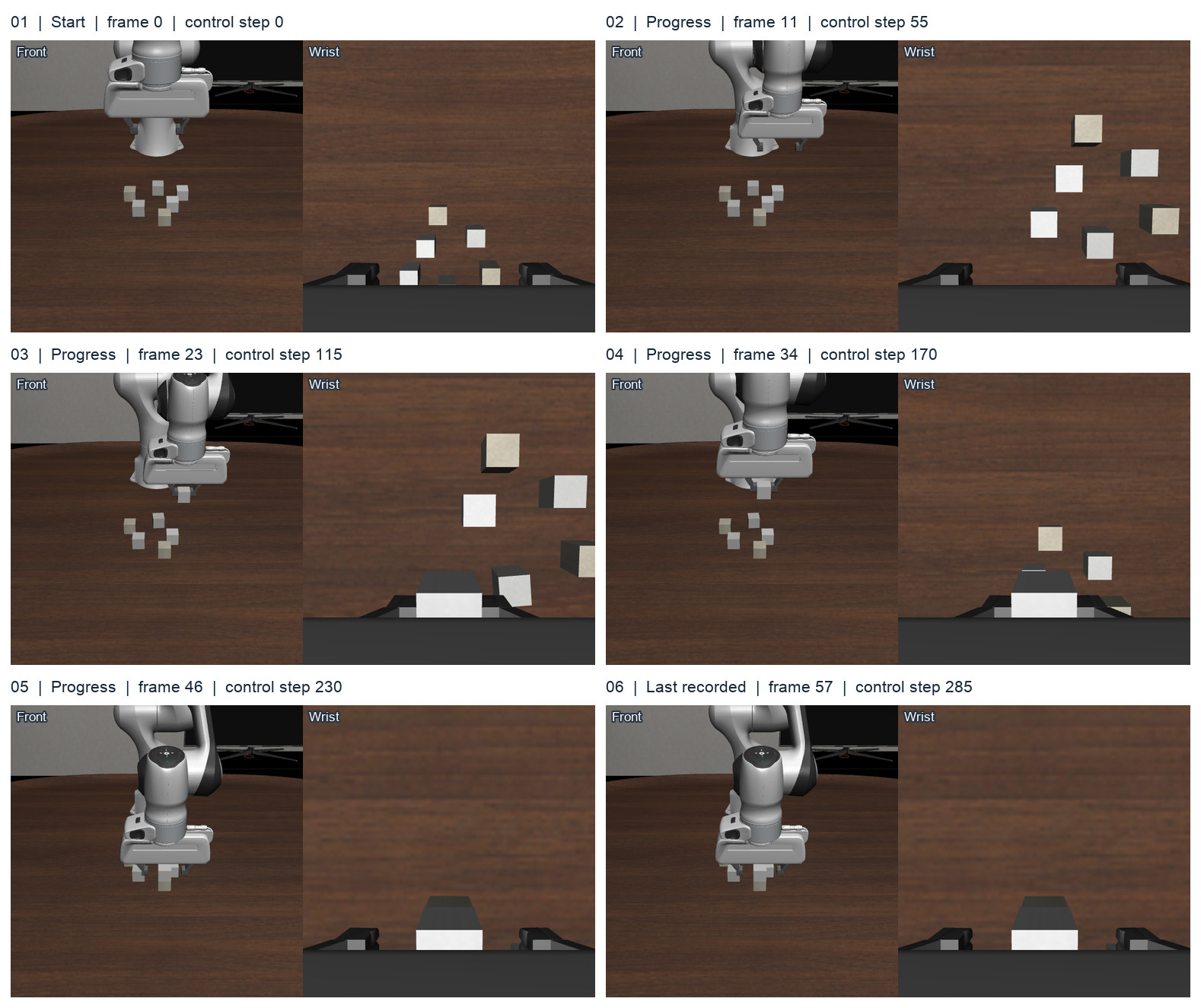}
\caption{Ordered material stacking. Six recorded observations from the demonstration.}
\label{fig:timeline-13}
\end{figure}
\clearpage
\subsection*{14. Rubber or plastic into cup}
Two candidate blocks are placed on opposite sides of a central cup. The instruction requests rubber or plastic. Across paired conditions, the requested material and its side are varied.
\begin{figure}[!ht]\centering
\includegraphics[width=\linewidth]{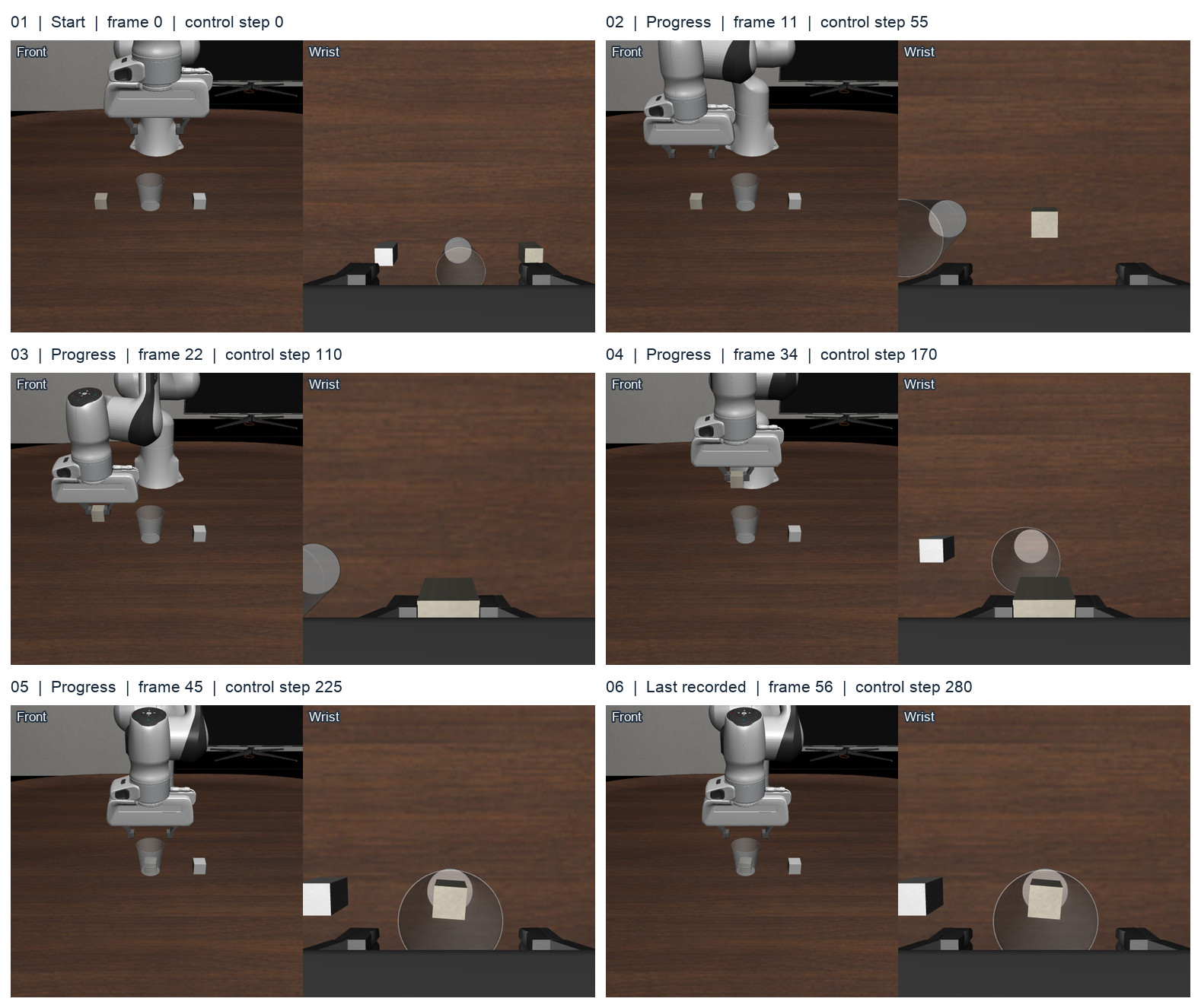}
\caption{Rubber or plastic into cup. Six recorded observations from the demonstration.}
\label{fig:timeline-14}
\end{figure}
\clearpage
\subsection*{15. Wood or plastic into cup}
Select the wood or plastic block named in the instruction and place it in the central cup. The paired layouts vary which side contains each material, allowing the target to be separated from a fixed side preference.
\begin{figure}[!ht]\centering
\includegraphics[width=\linewidth]{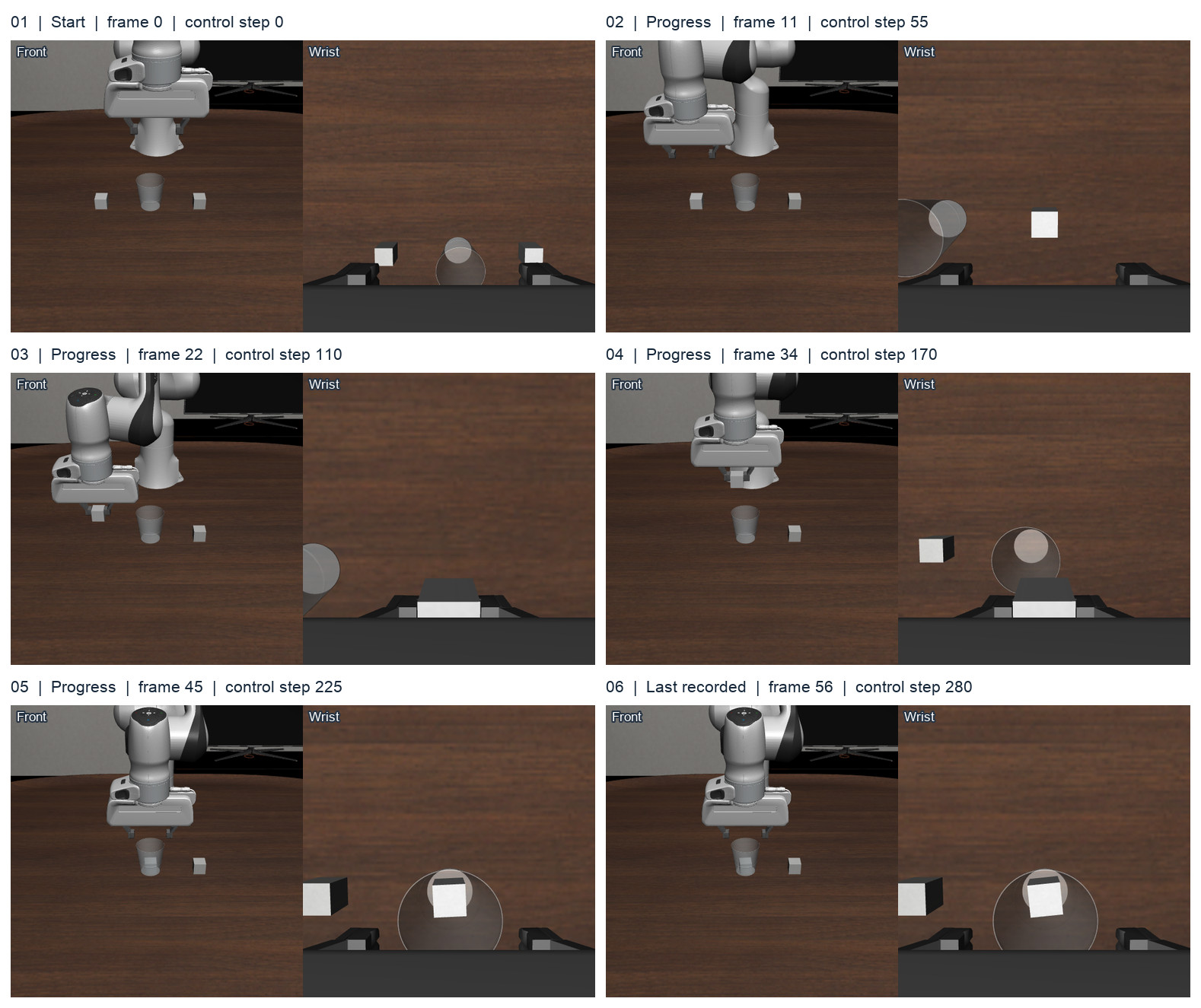}
\caption{Wood or plastic into cup. Six recorded observations from the demonstration.}
\label{fig:timeline-15}
\end{figure}
\clearpage
\subsection*{16. Three-material cup sorting}
Three blocks made of wood, rubber, and plastic occupy a triangular layout. The instruction names one block to be placed in the central cup. The other two blocks remain distractors.
\begin{figure}[!ht]\centering
\includegraphics[width=\linewidth]{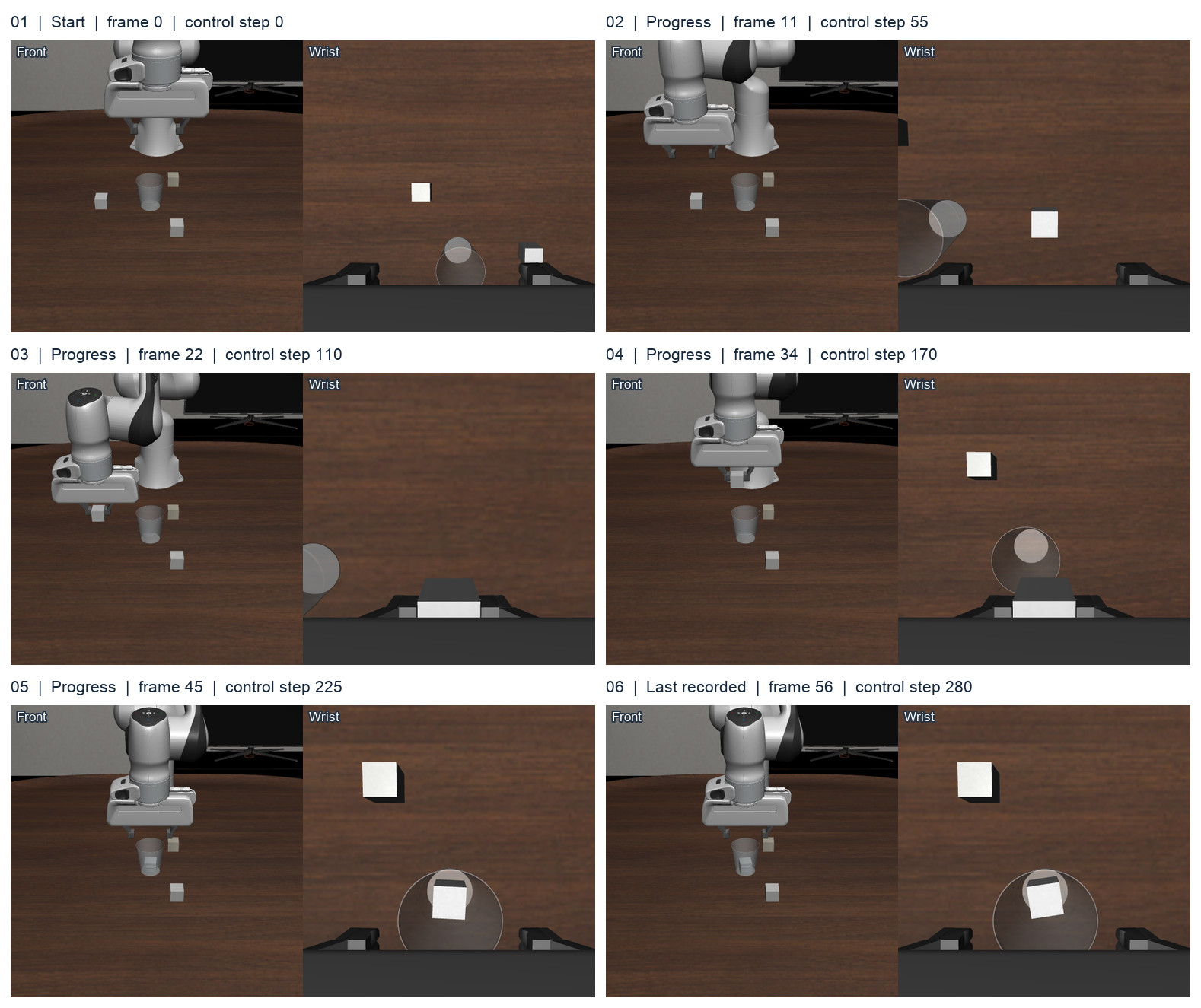}
\caption{Three-material cup sorting. Six recorded observations from the demonstration.}
\label{fig:timeline-16}
\end{figure}
\clearpage
\subsection*{17. Wood or rubber into cup}
Choose the instructed wood or rubber block from two candidates and place it in the central cup. The paired conditions exchange the materials across the two positions and vary the target instruction.
\begin{figure}[!ht]\centering
\includegraphics[width=\linewidth]{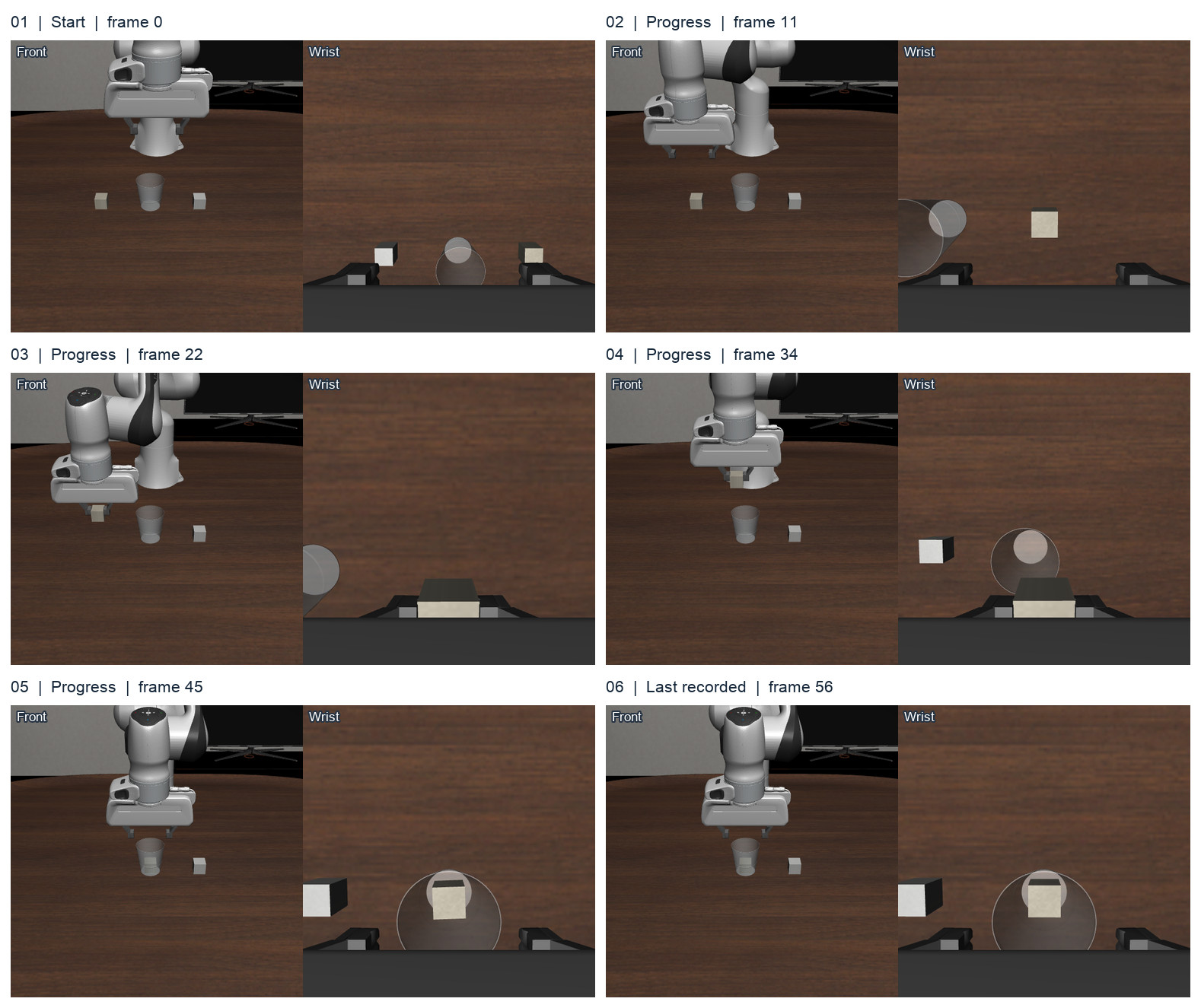}
\caption{Wood or rubber into cup. Six recorded observations from the demonstration.}
\label{fig:timeline-17}
\end{figure}
\clearpage
\subsection*{18. Ordered placement on plate}
Two blocks are placed on a plate in the requested order. The dataset includes paired orders for wood and rubber, wood and plastic, and rubber and plastic. Both the identities and the sequence matter.
\begin{figure}[!ht]\centering
\includegraphics[width=\linewidth]{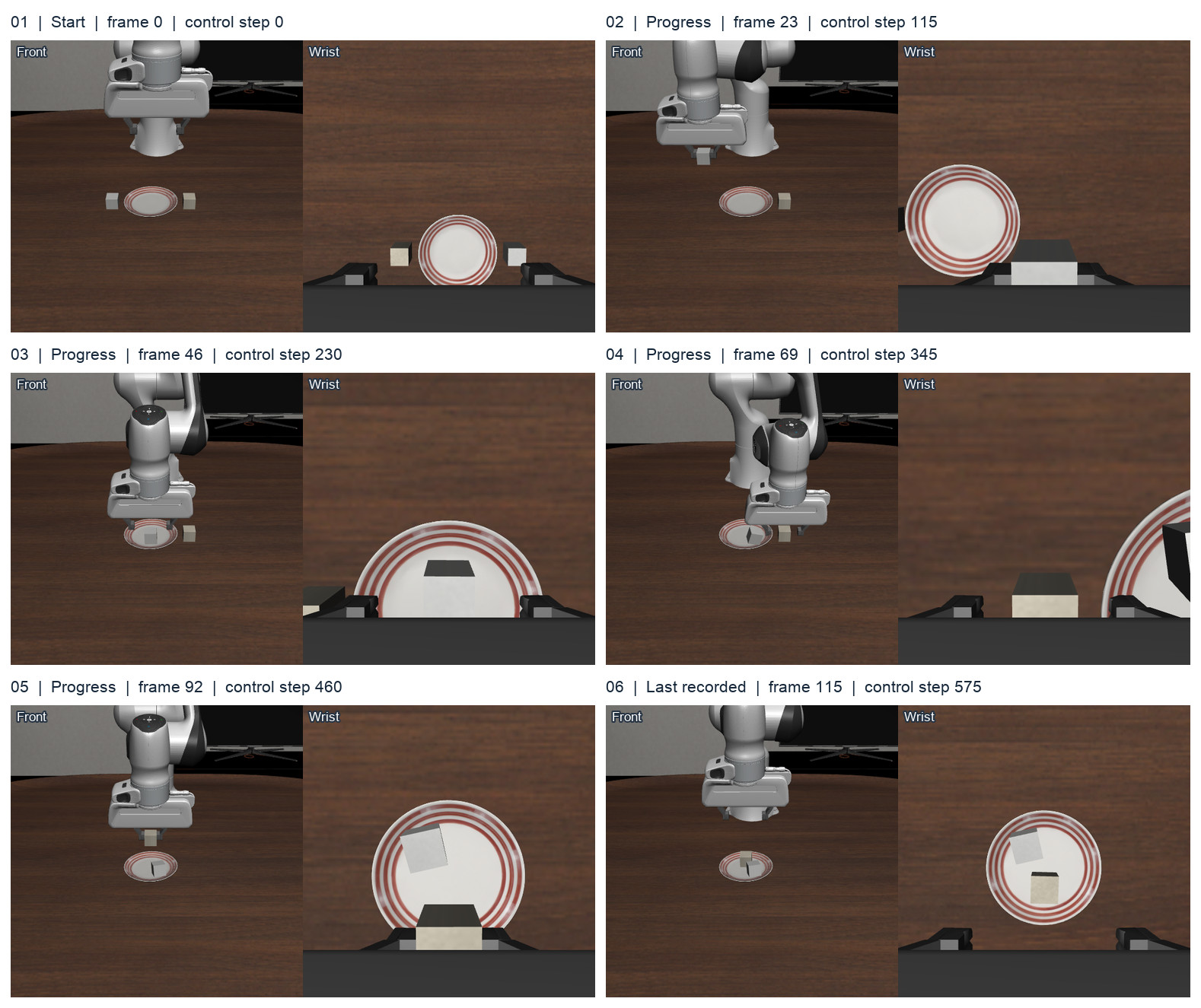}
\caption{Ordered placement on plate. Six recorded observations from the demonstration.}
\label{fig:timeline-18}
\end{figure}
\clearpage
\subsection*{19. Same material into same cup}
Six blocks comprise two examples of each of three materials. The robot transfers them into cups so that each material's pair ends in the same assigned cup. The final distribution determines success.
\begin{figure}[!ht]\centering
\includegraphics[width=\linewidth]{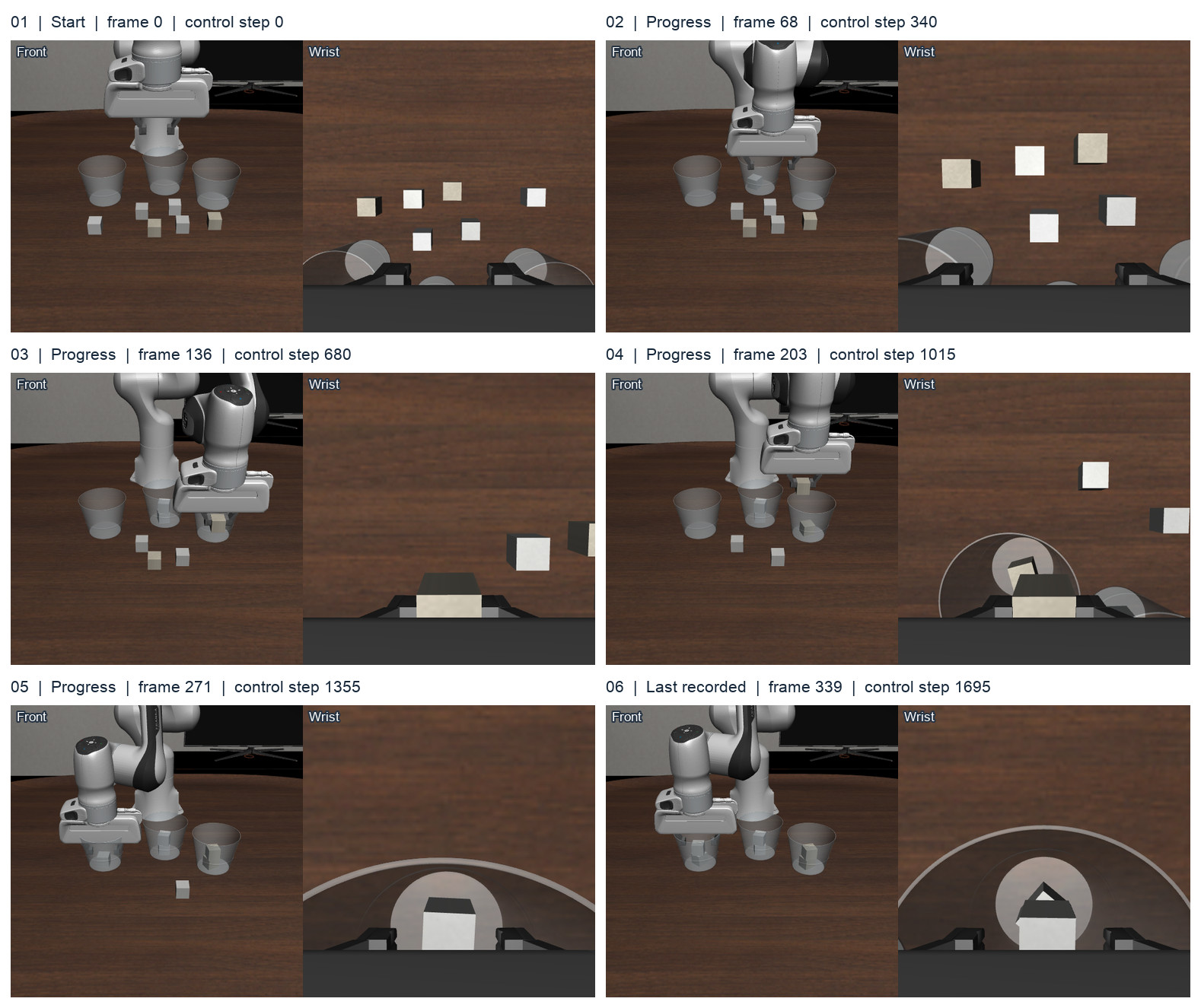}
\caption{Same material into same cup. Six recorded observations from the demonstration.}
\label{fig:timeline-19}
\end{figure}
\clearpage
\subsection*{20. Cube and reflective glass coaster}
First place the instructed material block in the specified reflective glass cup. Then move that cup to the instructed coaster. The task links a block-to-cup choice with a cup-to-coaster placement.
\begin{figure}[!ht]\centering
\includegraphics[width=\linewidth]{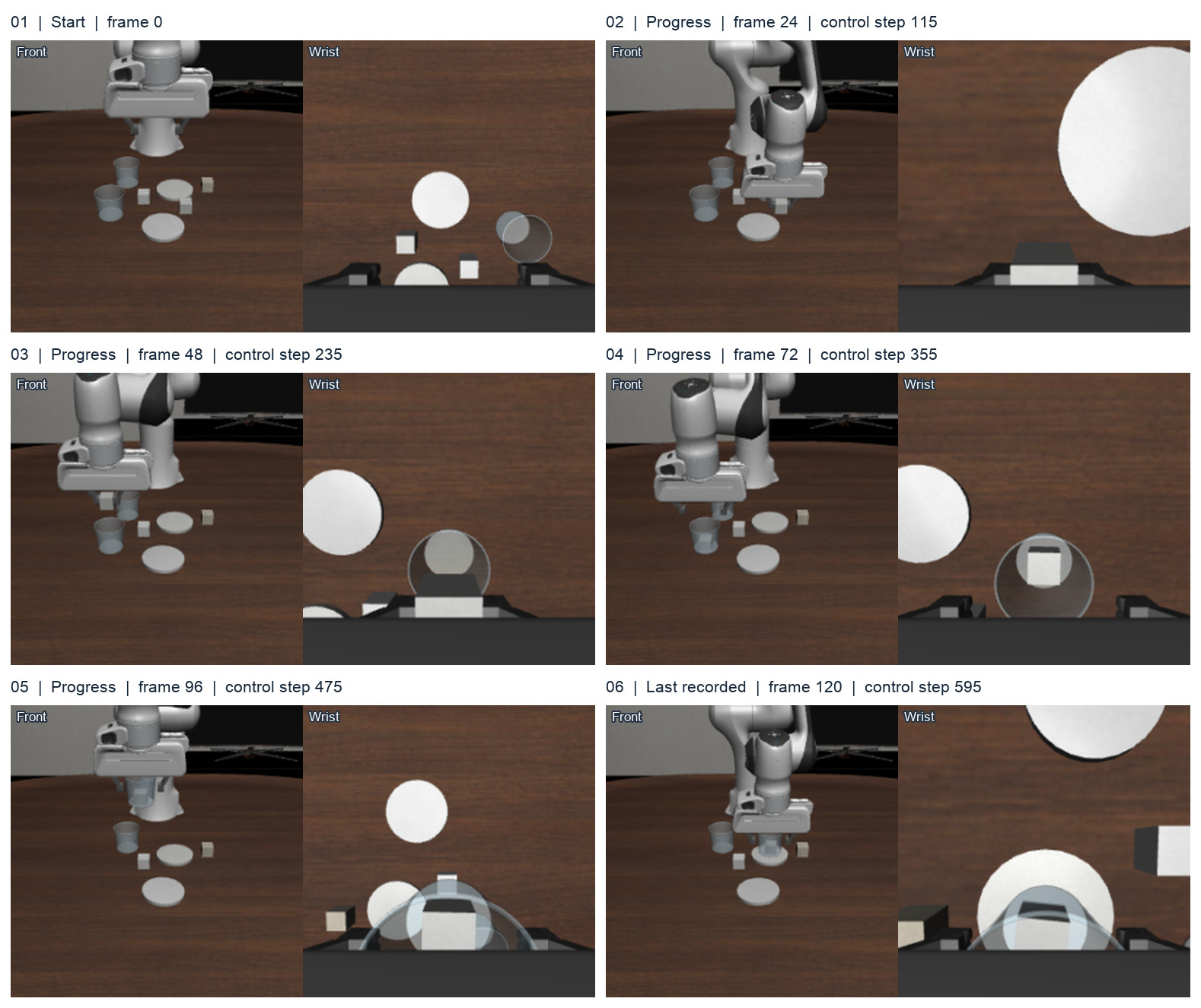}
\caption{Cube and reflective glass coaster. Six recorded observations from the demonstration.}
\label{fig:timeline-20}
\end{figure}
\clearpage
\subsection*{21. Six cubes into two cups}
Sort two wood, two rubber, and two plastic blocks into two cups. Each cup must contain one block of every material at the end. Later motions can disturb earlier placements, so the final contents are checked.
\begin{figure}[!ht]\centering
\includegraphics[width=\linewidth]{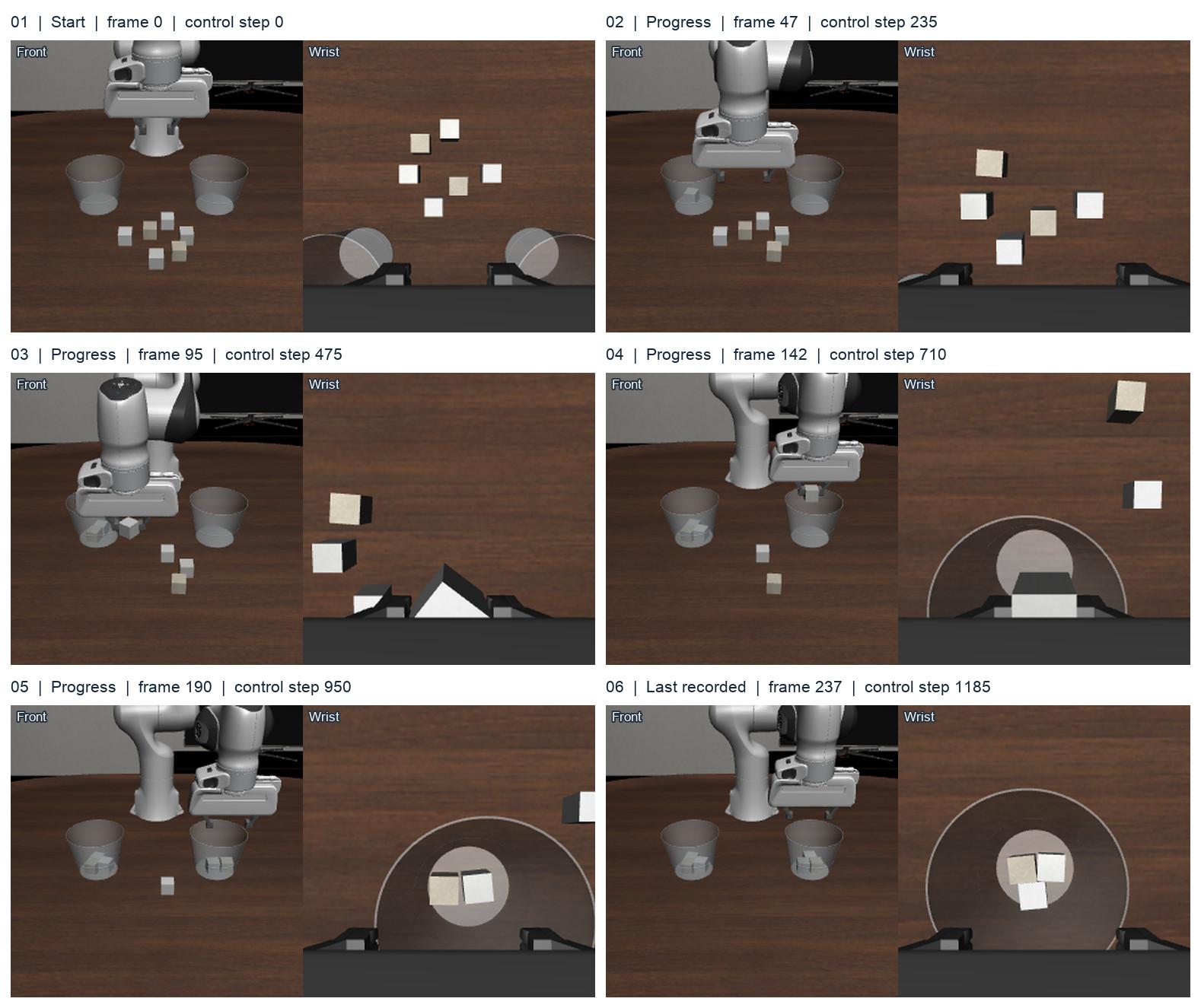}
\caption{Six cubes into two cups. Six recorded observations from the demonstration.}
\label{fig:timeline-21}
\end{figure}
\clearpage
\subsection*{22. Shared-shell glass and plastic cups}
Two cups share a shell while representing glass and plastic. The robot places a small block in the instructed cup. The paired conditions vary the target material and its left or right position.
\begin{figure}[!ht]\centering
\includegraphics[width=\linewidth]{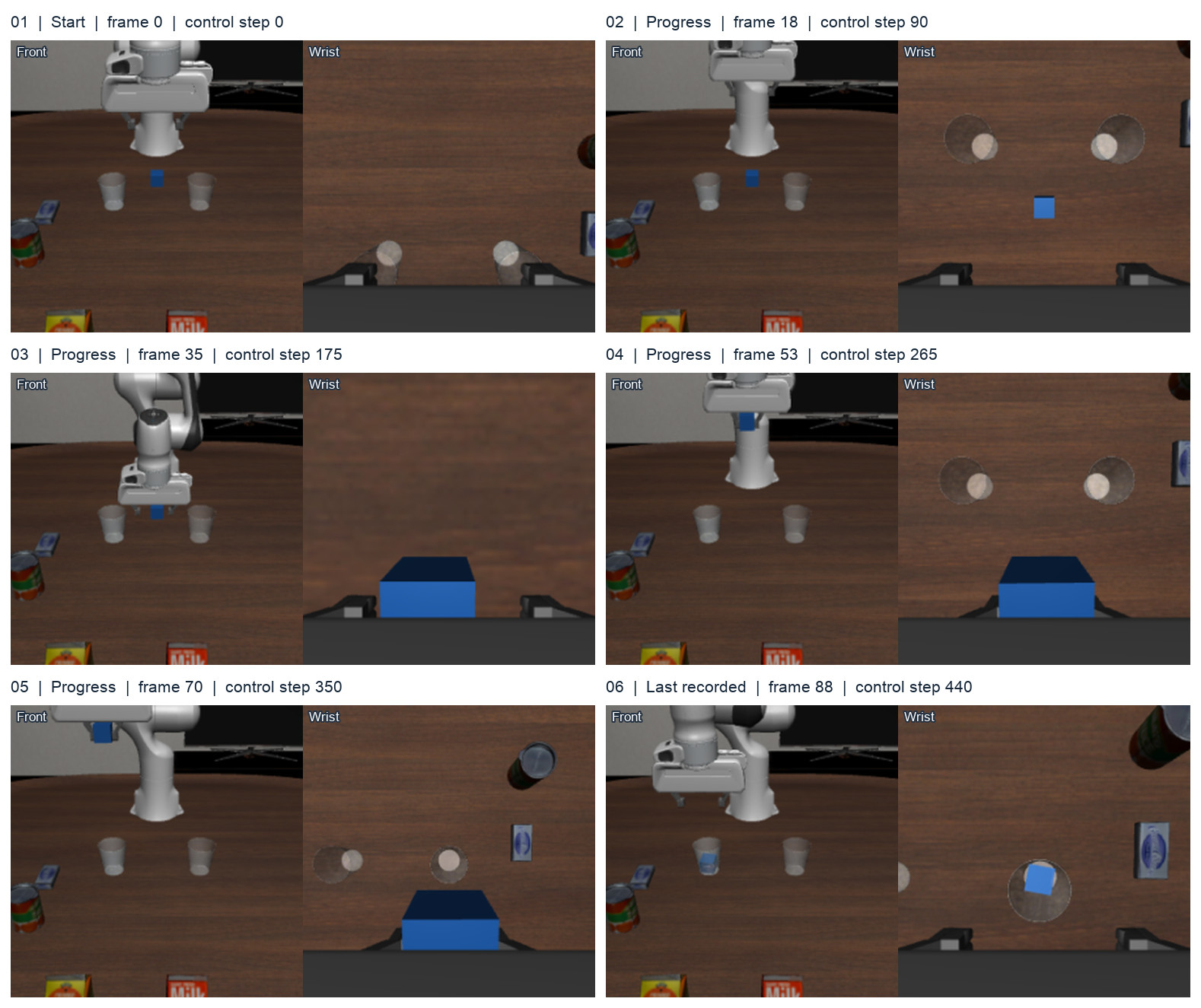}
\caption{Shared-shell glass and plastic cups. Six recorded observations from the demonstration.}
\label{fig:timeline-22}
\end{figure}
\clearpage
\subsection*{23. Paper and plastic cup sleeves}
Two beer glasses carry paper or plastic sleeves. The instruction asks for the glass with one specified sleeve. The target is defined by the sleeve material rather than by the glass itself.
\begin{figure}[!ht]\centering
\includegraphics[width=\linewidth]{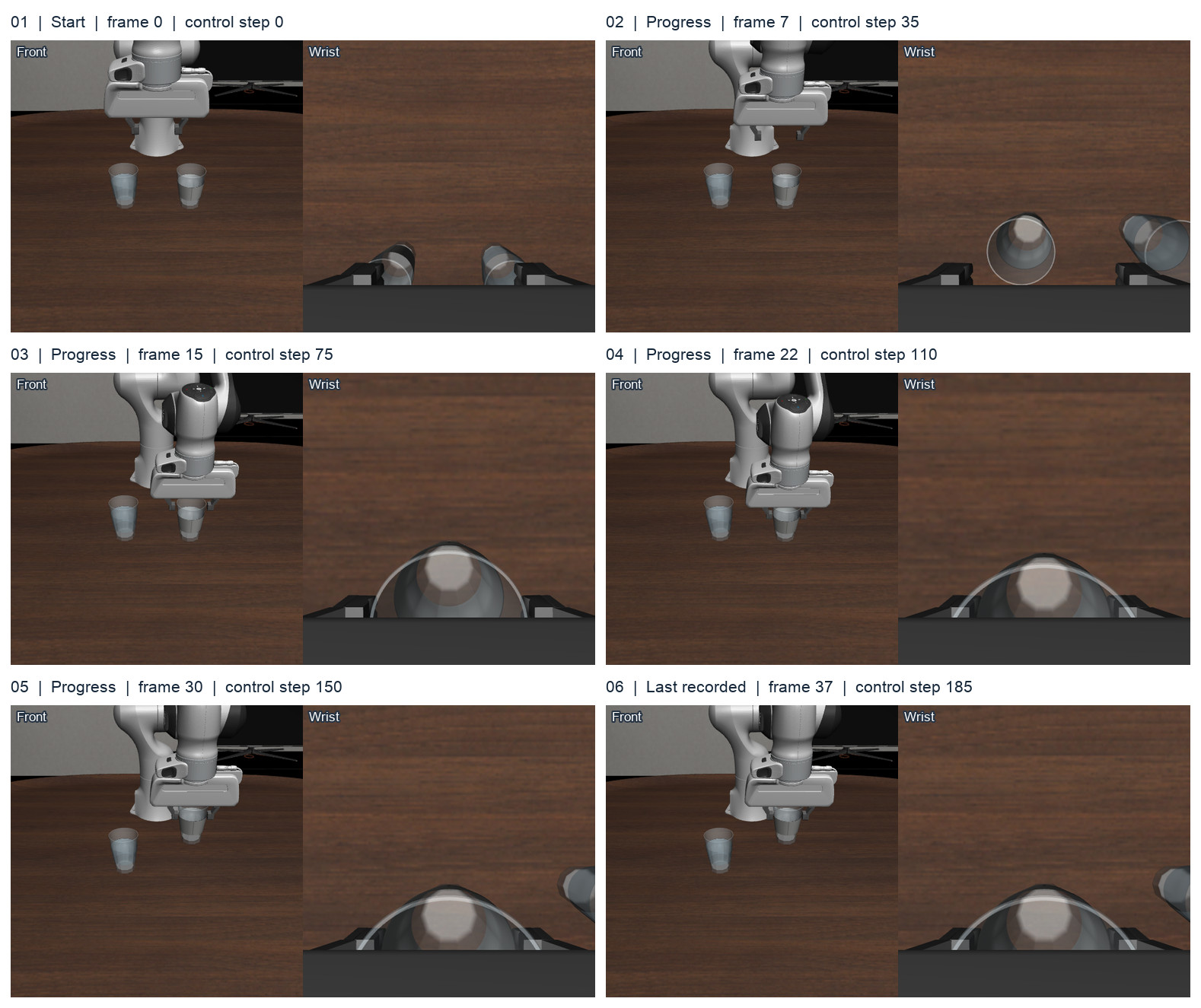}
\caption{Paper and plastic cup sleeves. Six recorded observations from the demonstration.}
\label{fig:timeline-23}
\end{figure}
\clearpage
\subsection*{24. Glass or opaque plastic cup}
Move the soup can into the instructed glass or opaque-plastic cup. The target material and the side of the cup vary across paired conditions. The two containers remain present in the scene.
\begin{figure}[!ht]\centering
\includegraphics[width=\linewidth]{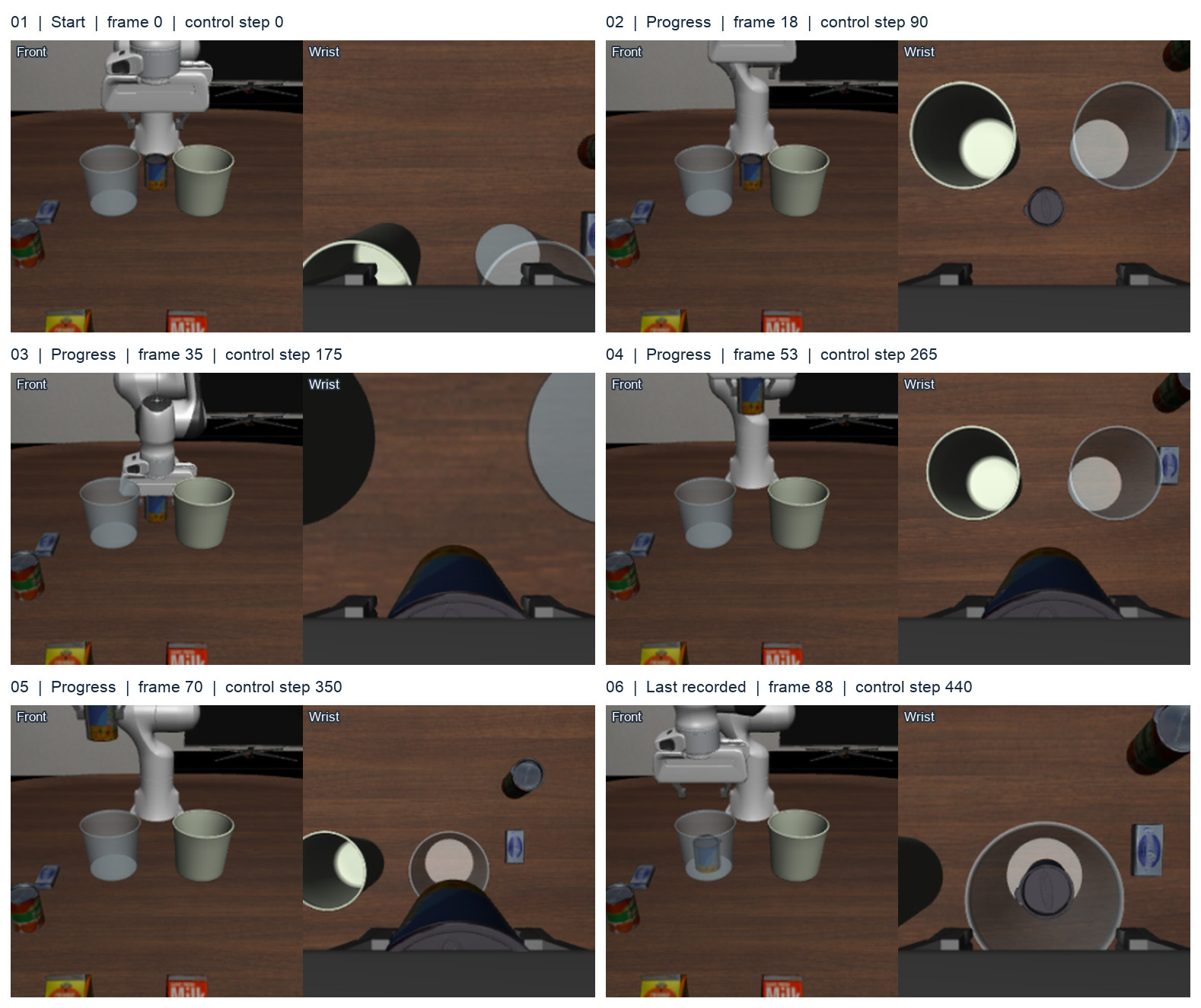}
\caption{Glass or opaque plastic cup. Six recorded observations from the demonstration.}
\label{fig:timeline-24}
\end{figure}
\clearpage
\subsection*{25. High and low reflective glass cups}
Place the soup can into the specified high- or low-reflectance glass cup. Paired conditions exchange the cup positions and target instruction. Both cups are glass and differ in their rendered reflectance.
\begin{figure}[!ht]\centering
\includegraphics[width=\linewidth]{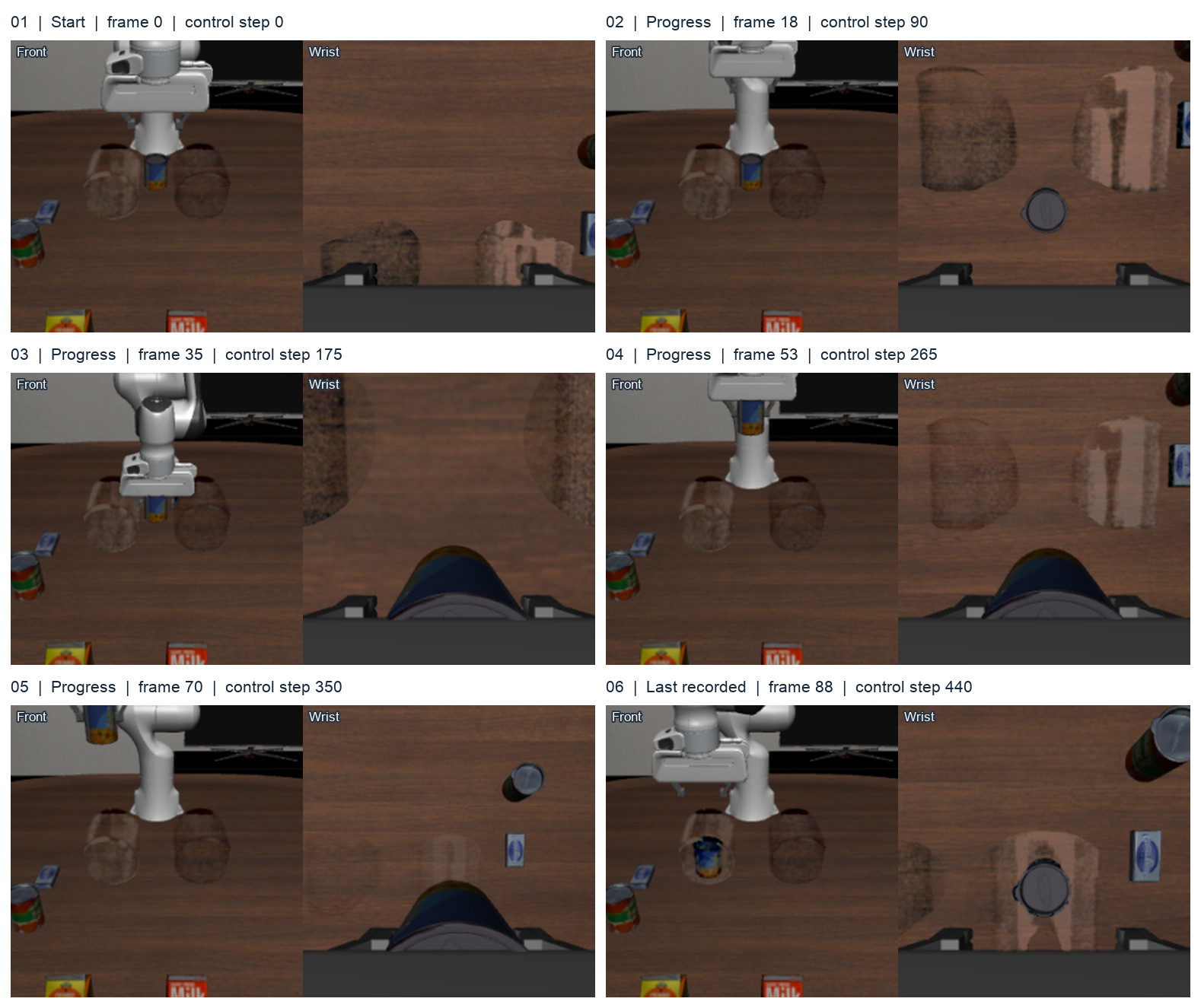}
\caption{High and low reflective glass cups. Six recorded observations from the demonstration.}
\label{fig:timeline-25}
\end{figure}
\clearpage
\subsection*{26. Plastic cup training view}
This training view selects the plastic-target conditions C and D from the shared-shell cup task. The corresponding demonstrations are shared with the parent collection.
\begin{figure}[!ht]\centering
\includegraphics[width=\linewidth]{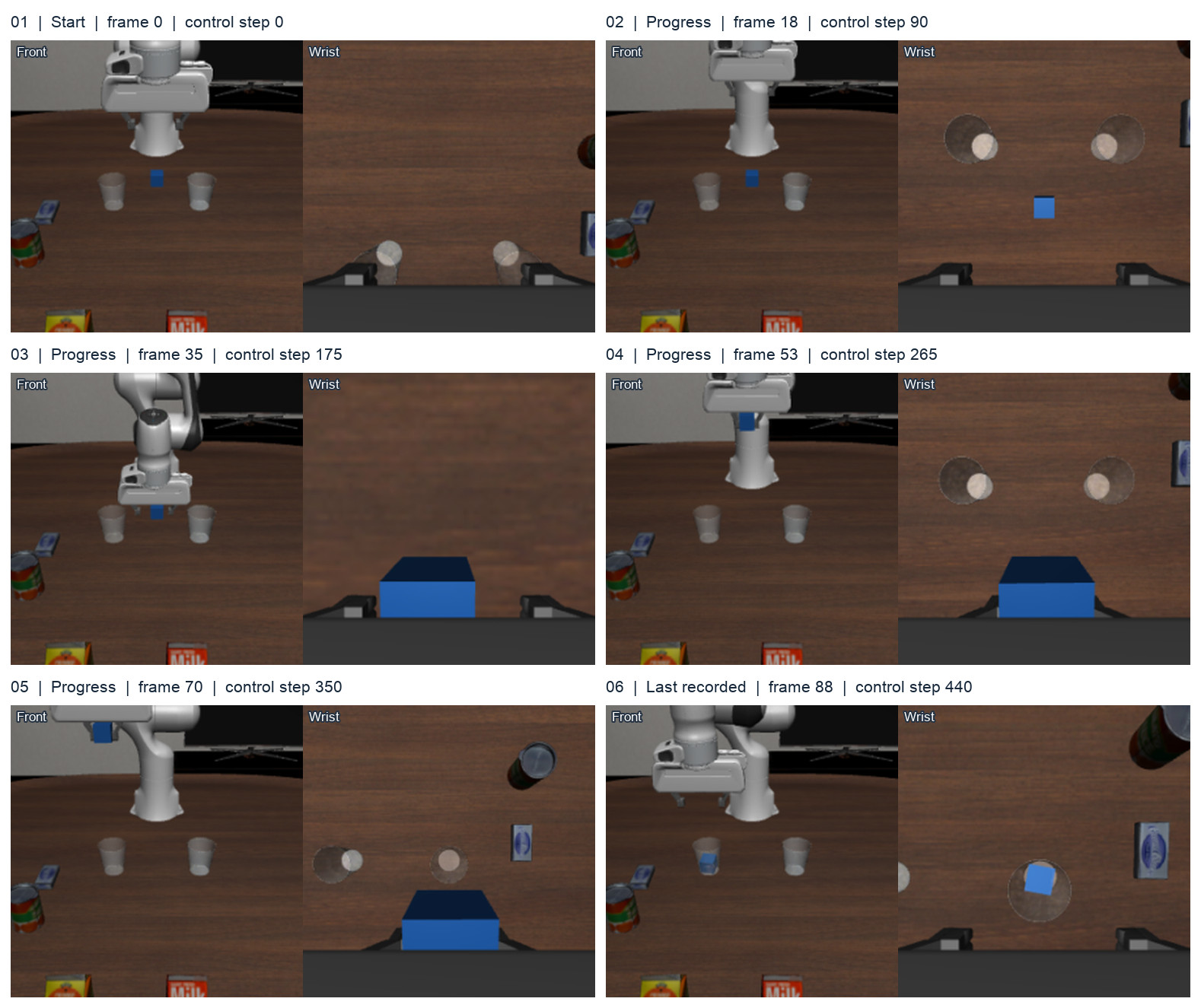}
\caption{Plastic cup training view. Six recorded observations from the demonstration.}
\label{fig:timeline-26}
\end{figure}
\clearpage
\subsection*{27. PETG and glass paired selection}
Pick up the alphabet soup can and place it in the instructed glass cup. The paired scene contains glass and PETG cups with controlled appearance and placement. The task records a material-dependent container choice.
\begin{figure}[!ht]\centering
\includegraphics[width=\linewidth]{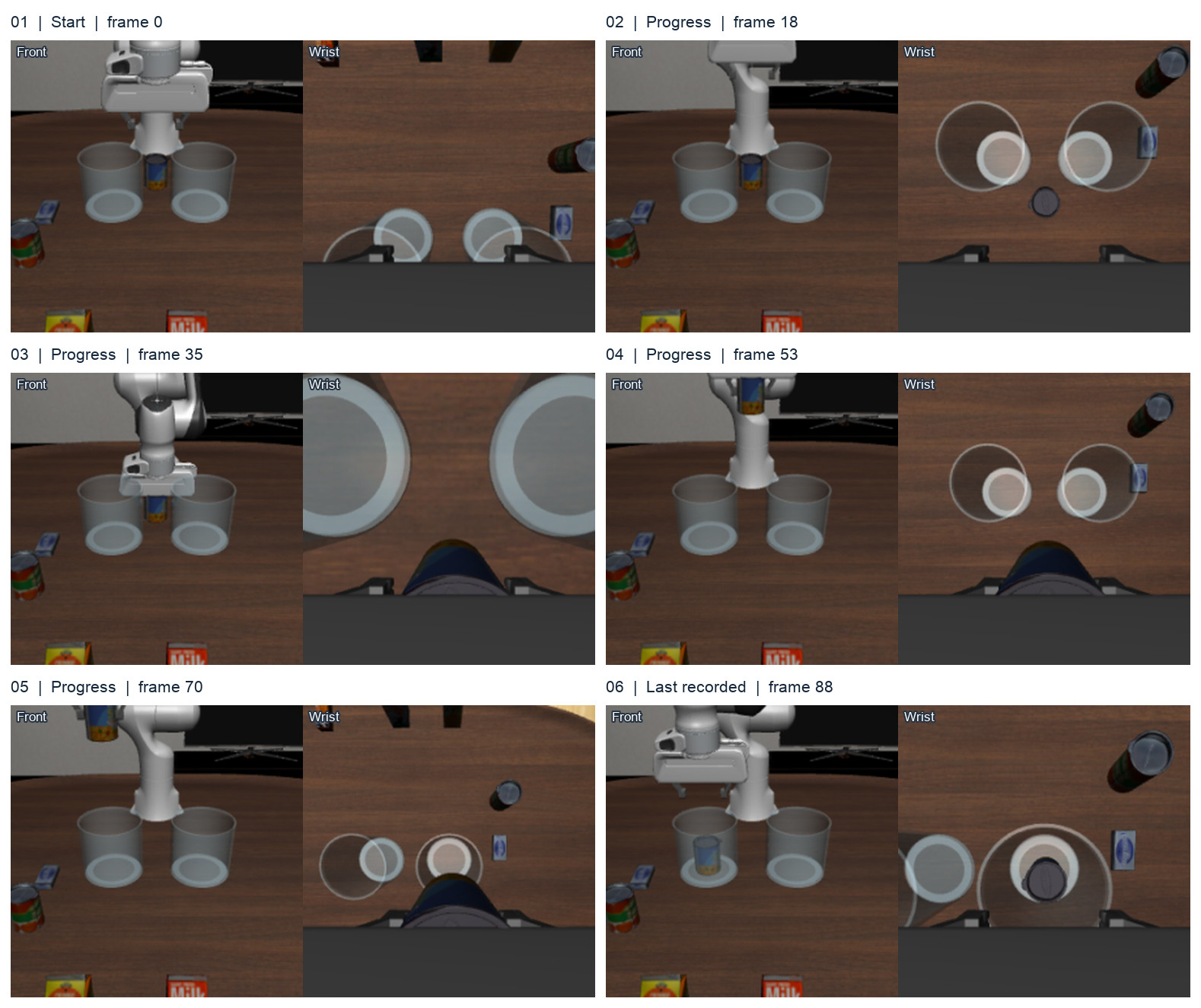}
\caption{PETG and glass paired selection. Six recorded observations from the demonstration.}
\label{fig:timeline-27}
\end{figure}
\clearpage
\subsection*{28. Material eight puzzle}
Move eight blocks into the specified arrangement on a three-by-three tray. Only a block adjacent to the empty cell may move into it. Ceramic, plastic, wood, and rubber identities determine the target pattern.
\begin{figure}[!ht]\centering
\includegraphics[width=\linewidth]{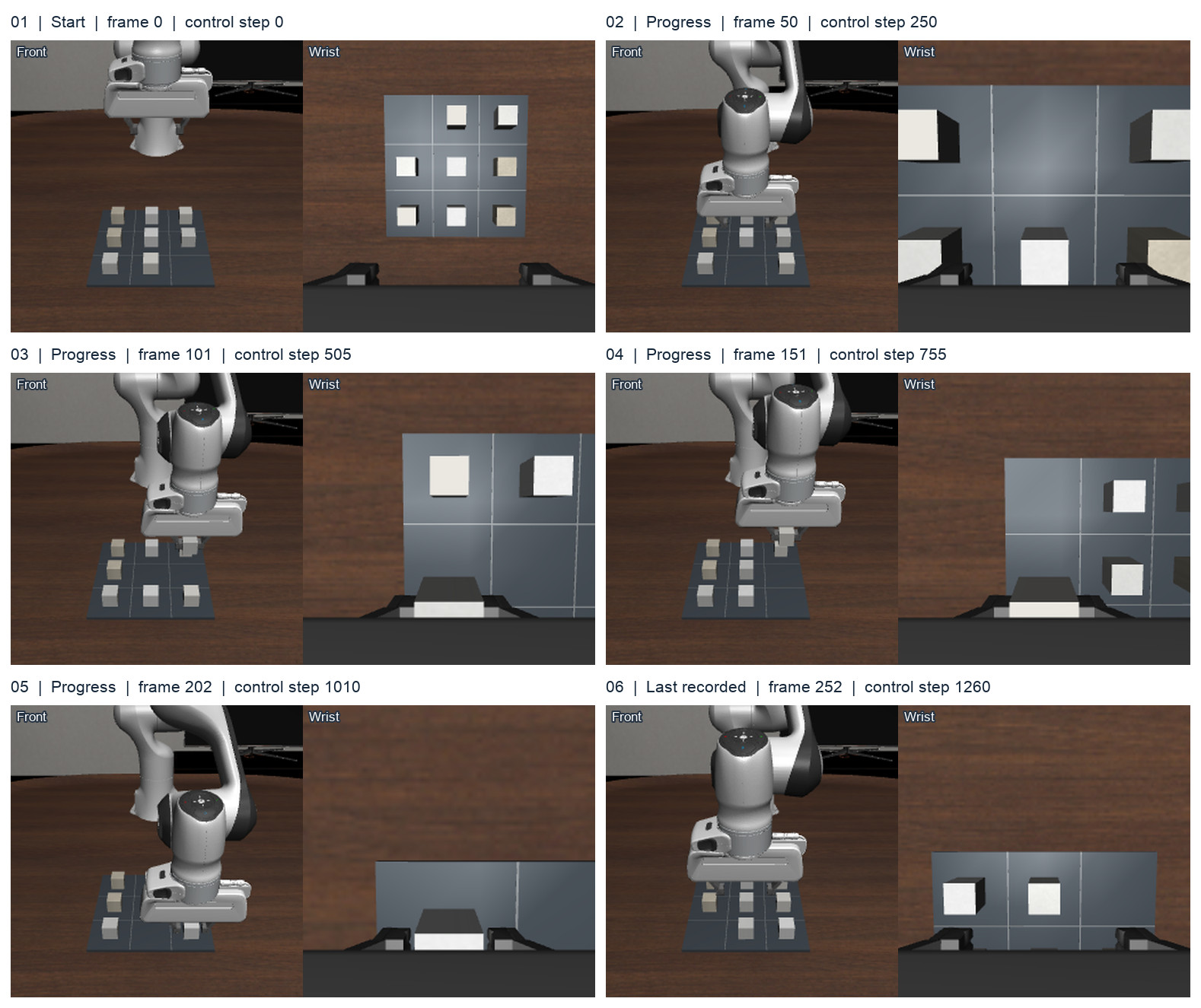}
\caption{Material eight puzzle. Six recorded observations from the demonstration.}
\label{fig:timeline-28}
\end{figure}
\clearpage
\subsection*{29. Water division puzzle}
Three containers have capacities of eight, five, and three balls. Transfer balls between selected containers until the source is empty or the destination is full. The goal is four balls in each of the first two containers and none in the third.
\begin{figure}[!ht]\centering
\includegraphics[width=\linewidth]{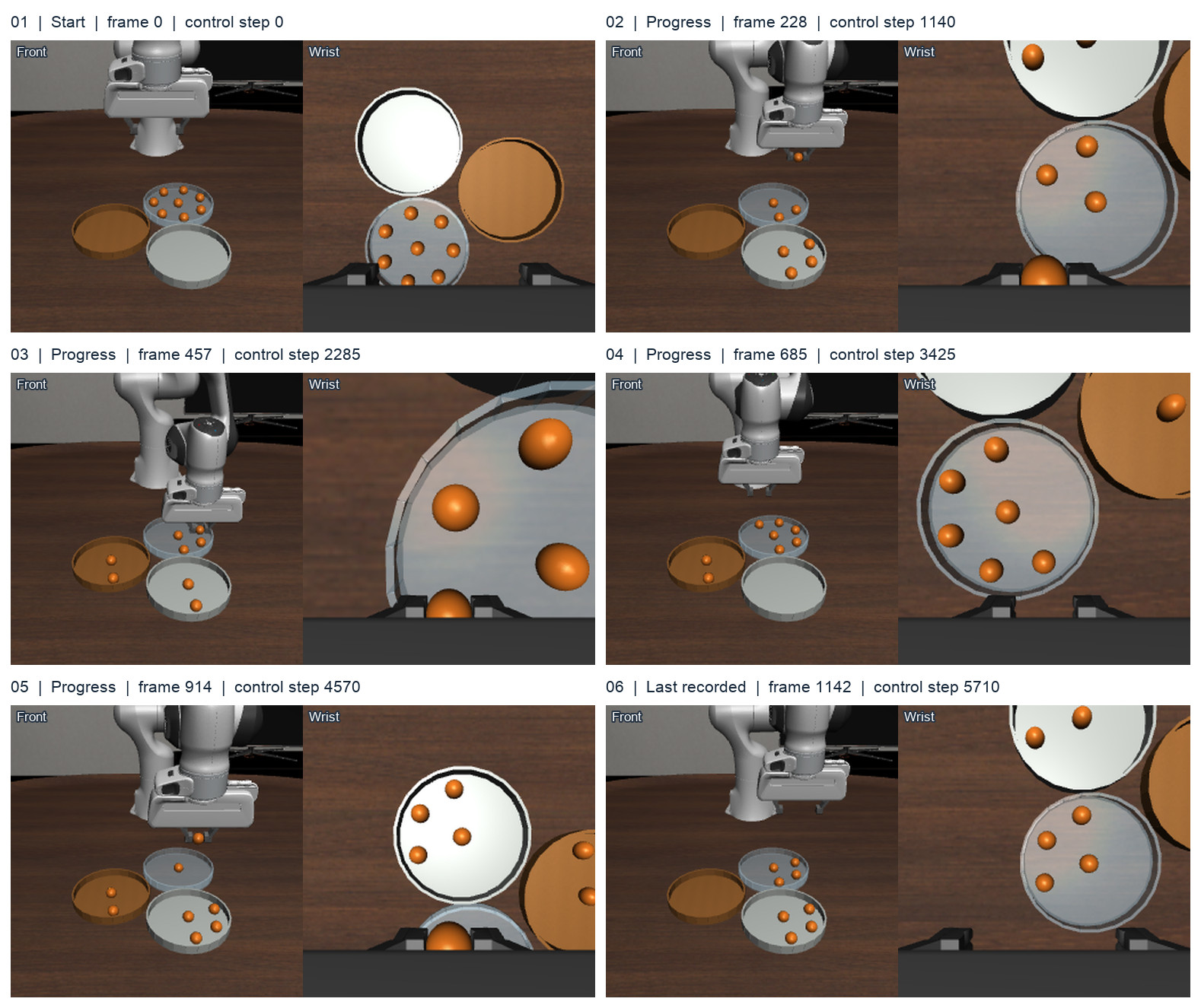}
\caption{Water division puzzle. Six recorded observations from the demonstration.}
\label{fig:timeline-29}
\end{figure}
\clearpage
\subsection*{30. Material block game}
Two players alternate removing blocks. A move selects one material and removes a positive number of its blocks. The player taking the last block wins, so the robot must choose both a material and a quantity.
\begin{figure}[!ht]\centering
\includegraphics[width=\linewidth]{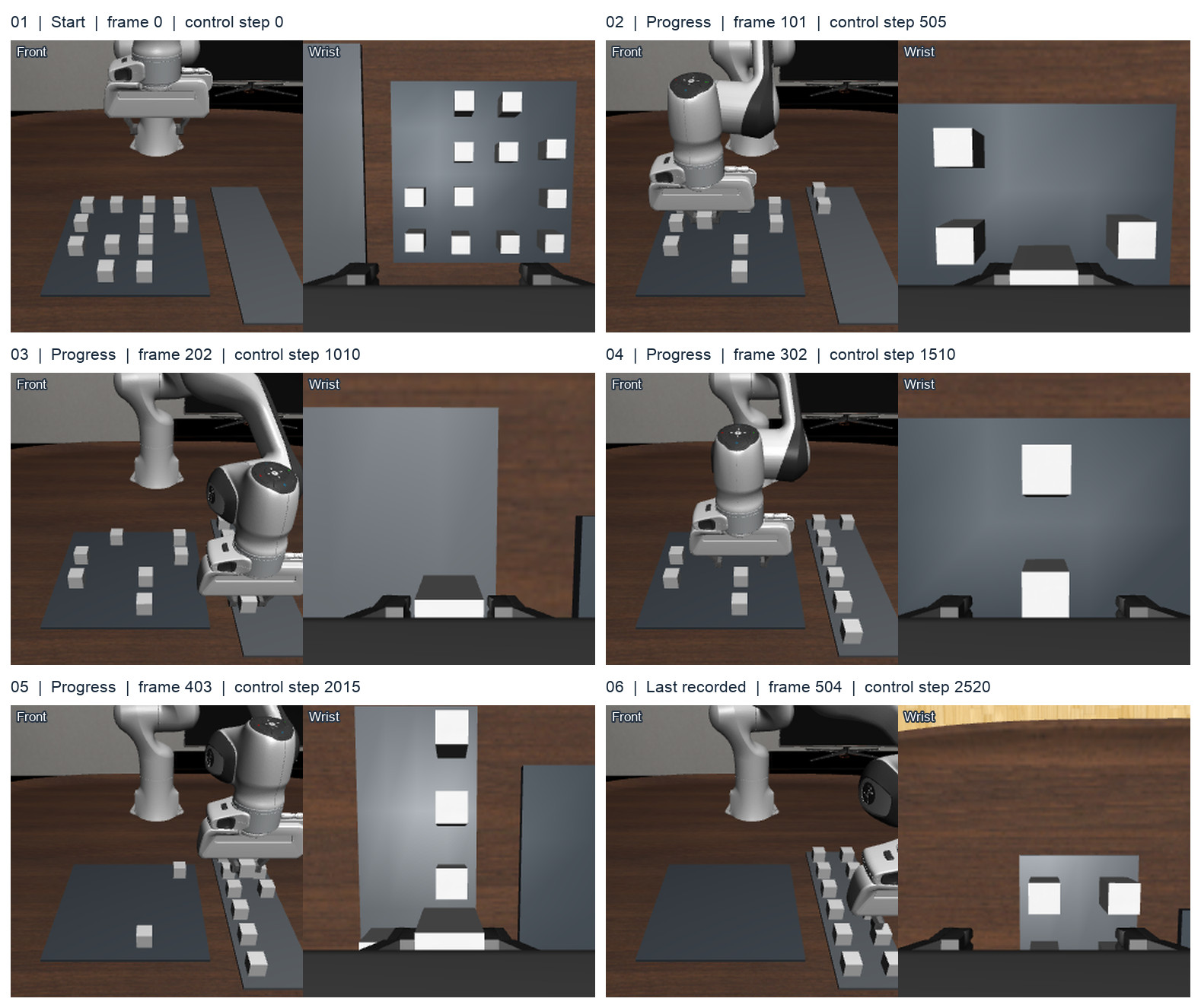}
\caption{Material block game. Six recorded observations from the demonstration.}
\label{fig:timeline-30}
\end{figure}
\clearpage
\subsection*{31. Material Sudoku}
Fill the empty cells of a four-by-four tray using glass, plastic, wood, and rubber blocks. Every row, column, and two-by-two region must contain each material once. Previously placed blocks remain fixed.
\begin{figure}[!ht]\centering
\includegraphics[width=\linewidth]{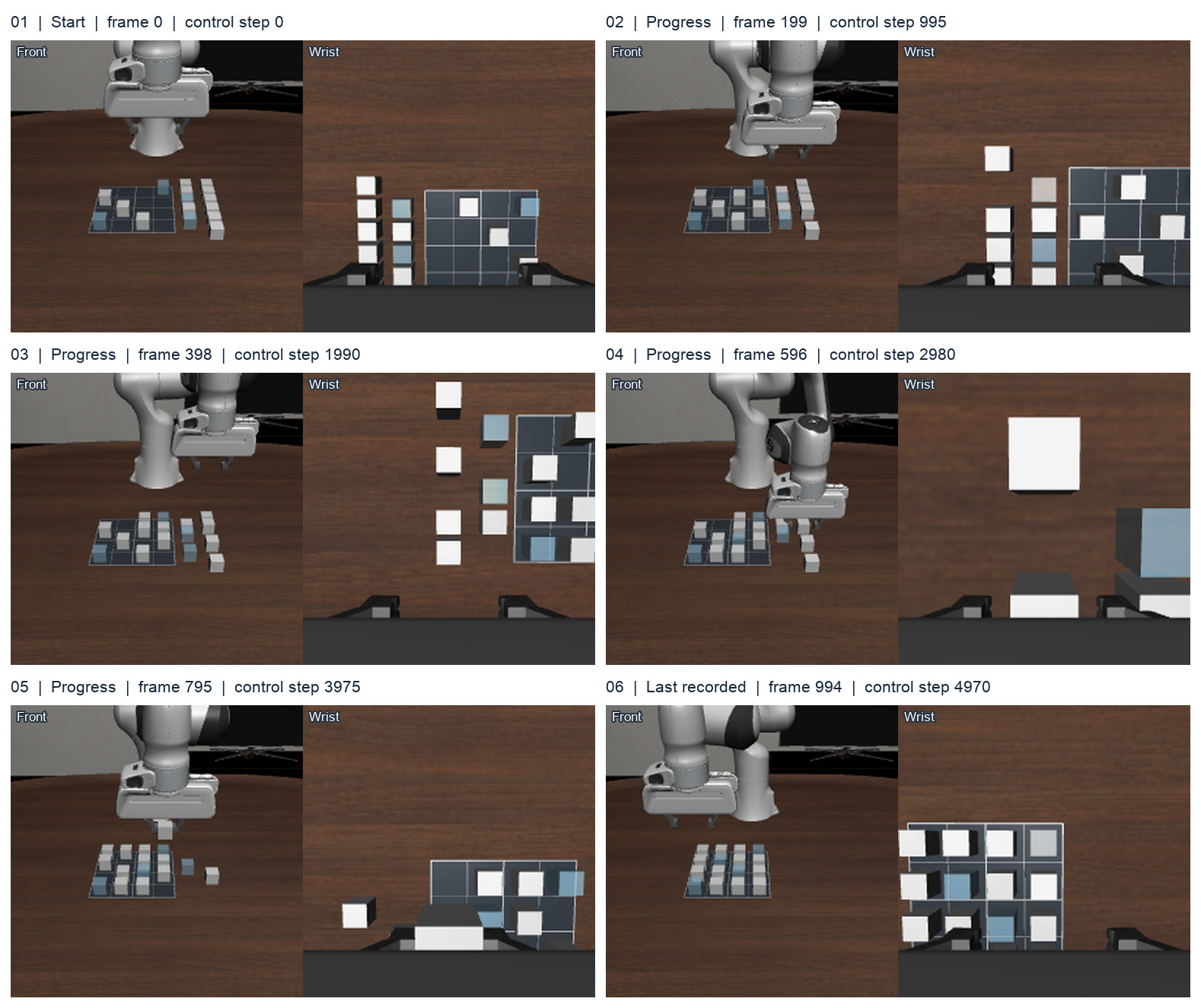}
\caption{Material Sudoku. Six recorded observations from the demonstration.}
\label{fig:timeline-31}
\end{figure}
\clearpage
\subsection*{32. Material bridge network}
Choose material bridges to connect five nodes at minimum prescribed cost. Each available bridge can be used at most once. The robot places selected blocks on their corresponding connections.
\begin{figure}[!ht]\centering
\includegraphics[width=\linewidth]{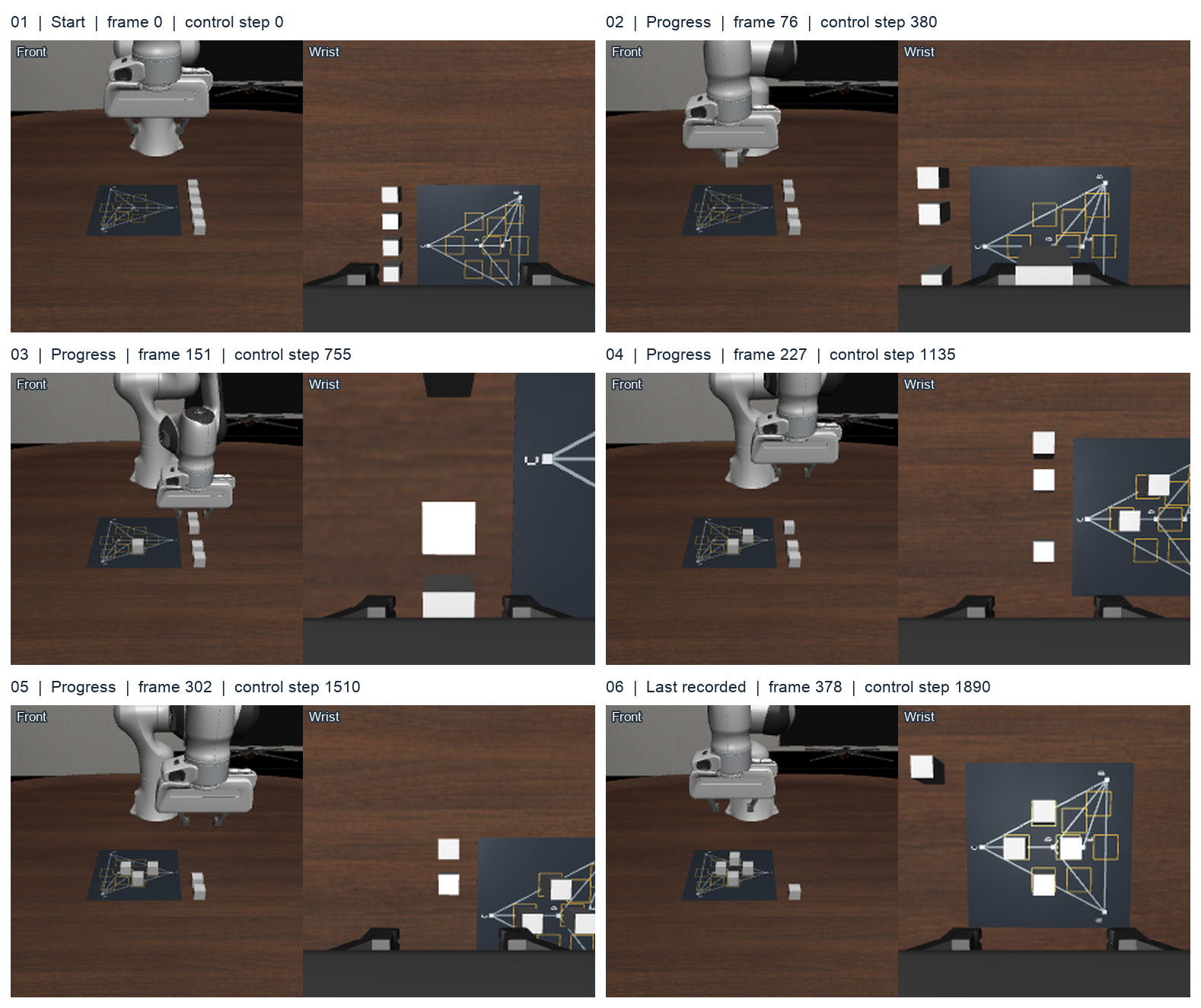}
\caption{Material bridge network. Six recorded observations from the demonstration.}
\label{fig:timeline-32}
\end{figure}
\clearpage
\subsection*{33. Material logistics scheduling}
Two queues supply blocks in a fixed order. The robot must ship them in the requested sequence, using a last-in-first-out temporary stack of capacity two when necessary. Shipped blocks cannot be recalled.
\begin{figure}[!ht]\centering
\includegraphics[width=\linewidth]{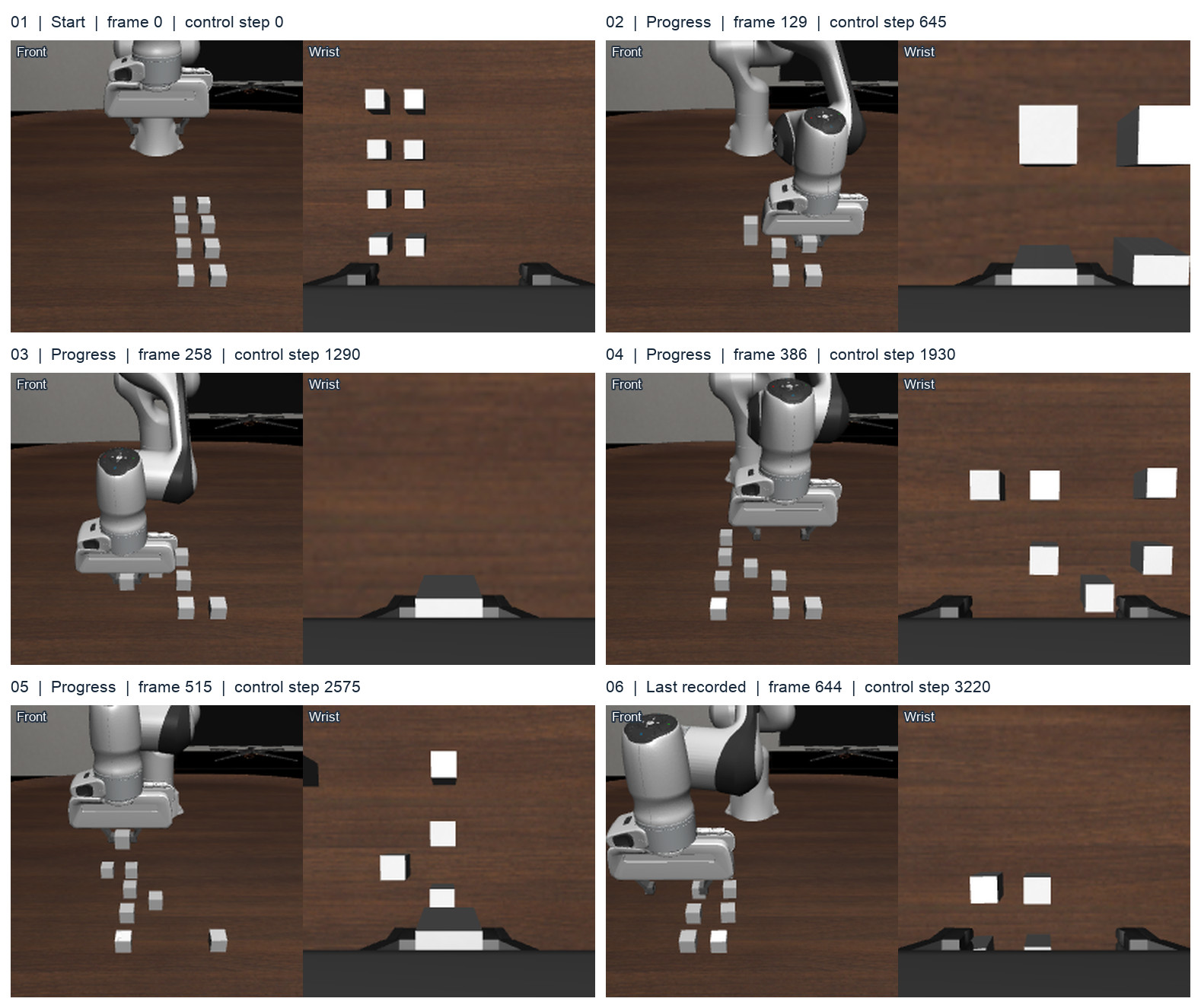}
\caption{Material logistics scheduling. Six recorded observations from the demonstration.}
\label{fig:timeline-33}
\end{figure}
\clearpage
\subsection*{34. Rule induction and composition}
Examples demonstrate two material transformation rules. Apply rule A and then rule B to each of four inputs, placing the resulting materials in the corresponding output positions. The task requires composing the inferred mappings.
\begin{figure}[!ht]\centering
\includegraphics[width=\linewidth]{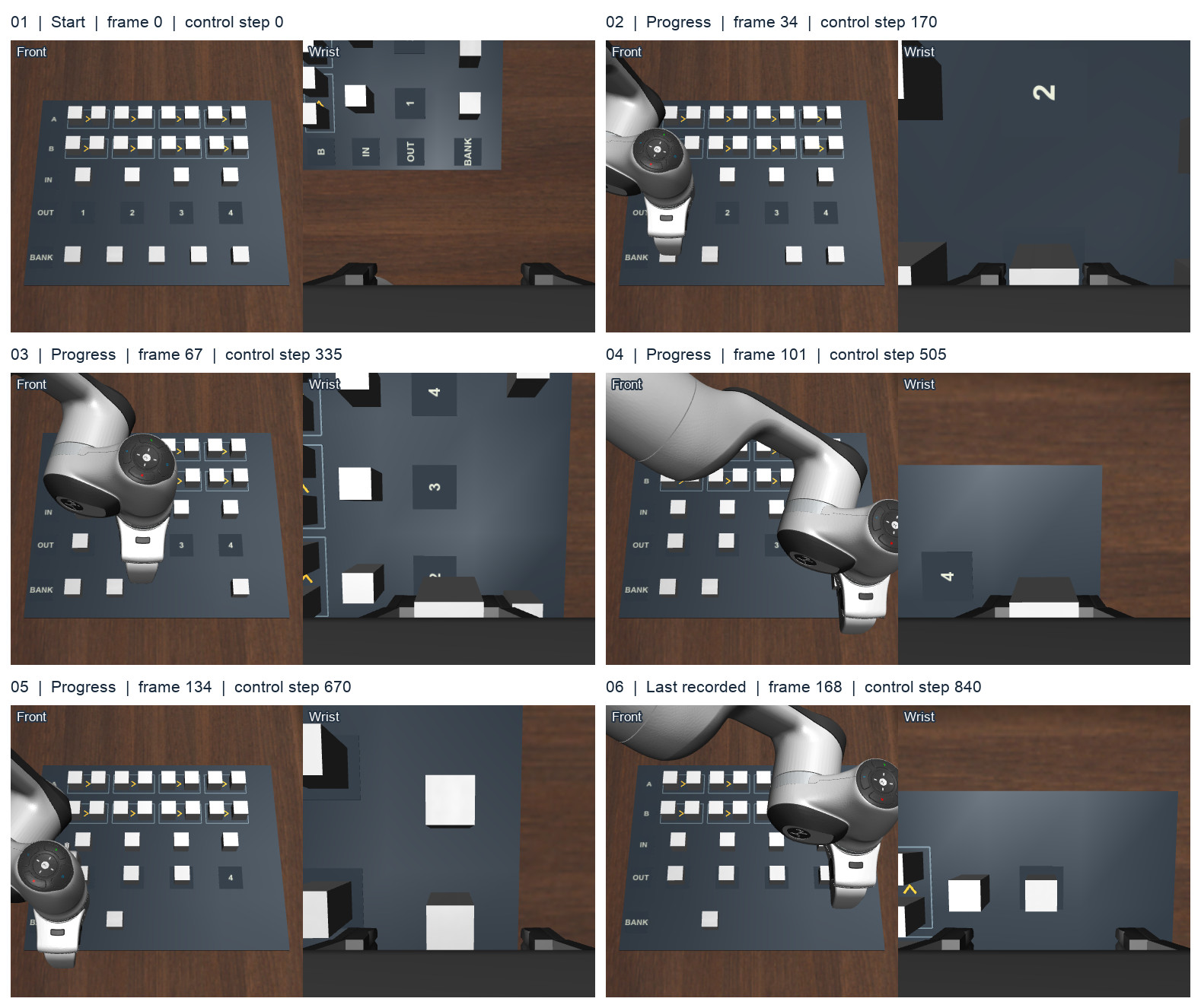}
\caption{Rule induction and composition. Six recorded observations from the demonstration.}
\label{fig:timeline-34}
\end{figure}
\clearpage
\subsection*{35. Material logic puzzle}
Arrange all blocks in a row subject to the given ordering and adjacency constraints. Ceramic must be left of metal, plastic immediately right of wood, and the ceramic-rubber separation must match the instruction. Rubber cannot occupy the fifth position.
\begin{figure}[!ht]\centering
\includegraphics[width=\linewidth]{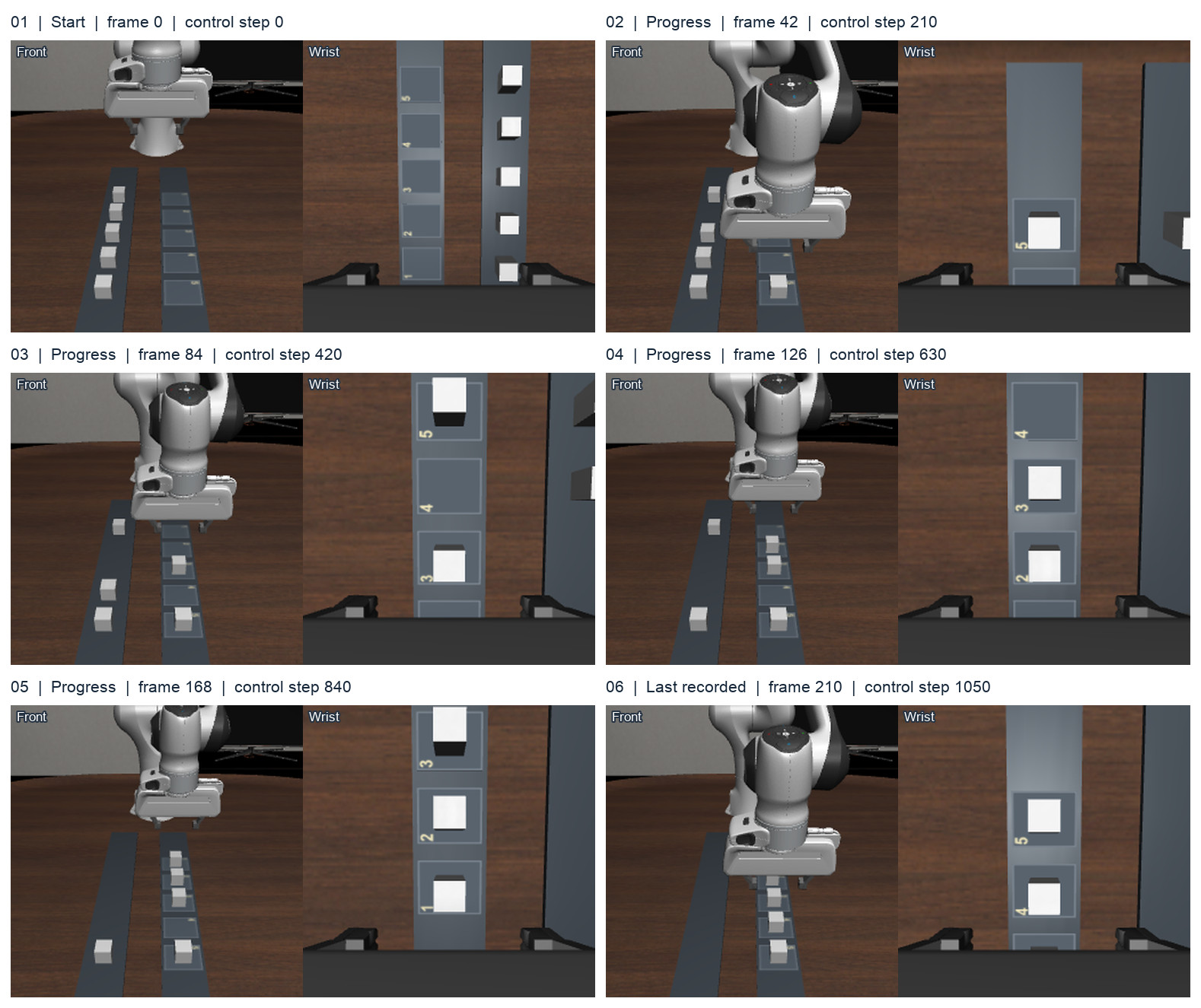}
\caption{Material logic puzzle. Six recorded observations from the demonstration.}
\label{fig:timeline-35}
\end{figure}
\clearpage
\subsection*{36. Material key maze}
Navigate a room network from start to goal. Material keys open specified doors and are consumed when used; the robot may carry at most two keys. The instruction also includes a one-way passage and asks for a shortest operation sequence.
\begin{figure}[!ht]\centering
\includegraphics[width=\linewidth]{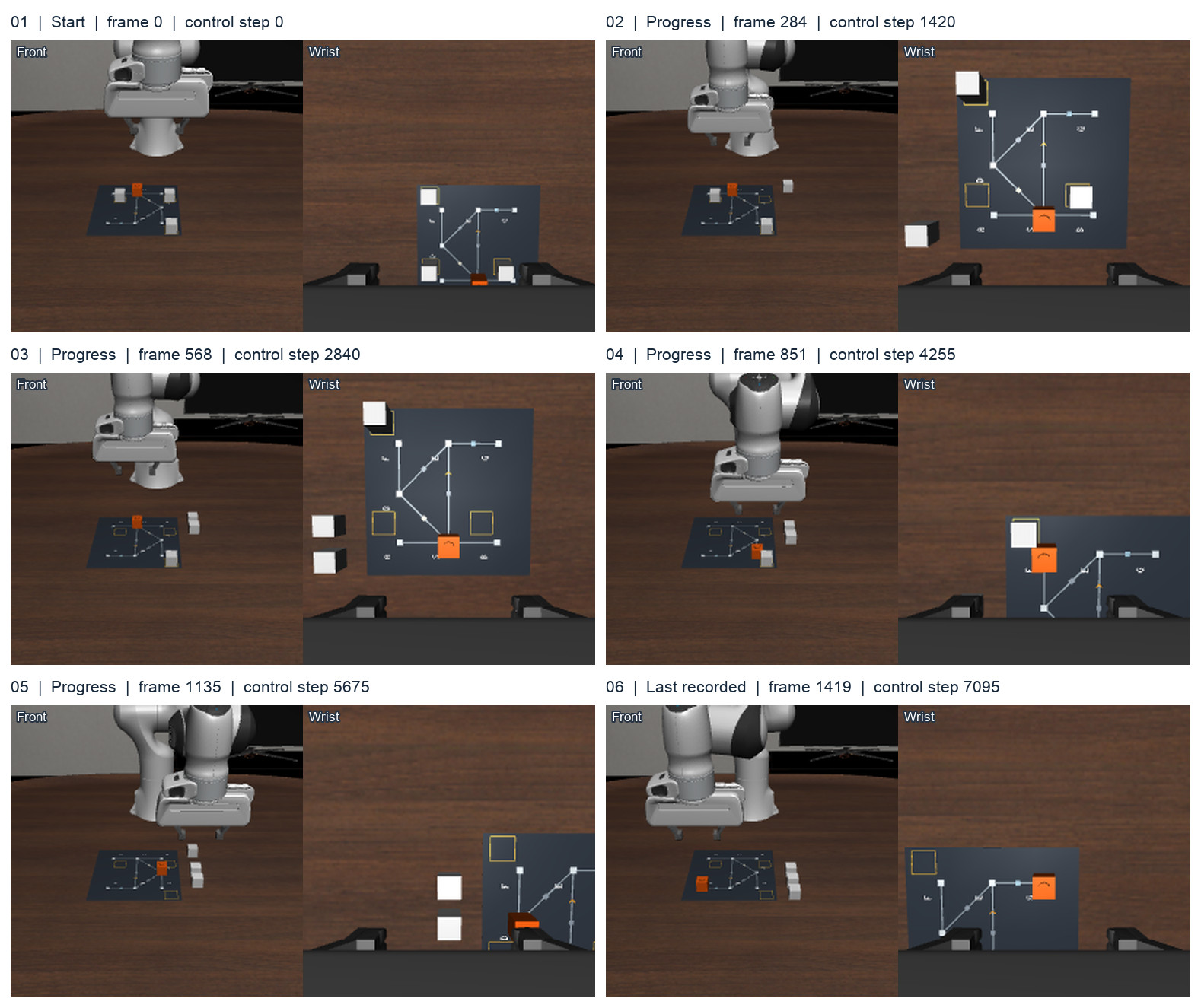}
\caption{Material key maze. Six recorded observations from the demonstration.}
\label{fig:timeline-36}
\end{figure}
\clearpage
\subsection*{37. Compatibility rearrangement}
Move all blocks into compatible workstations, with one block per station. Each station accepts only specified materials, and a move may place a block only in an empty station. The robot must order the transfers to reach a valid assignment.
\begin{figure}[!ht]\centering
\includegraphics[width=\linewidth]{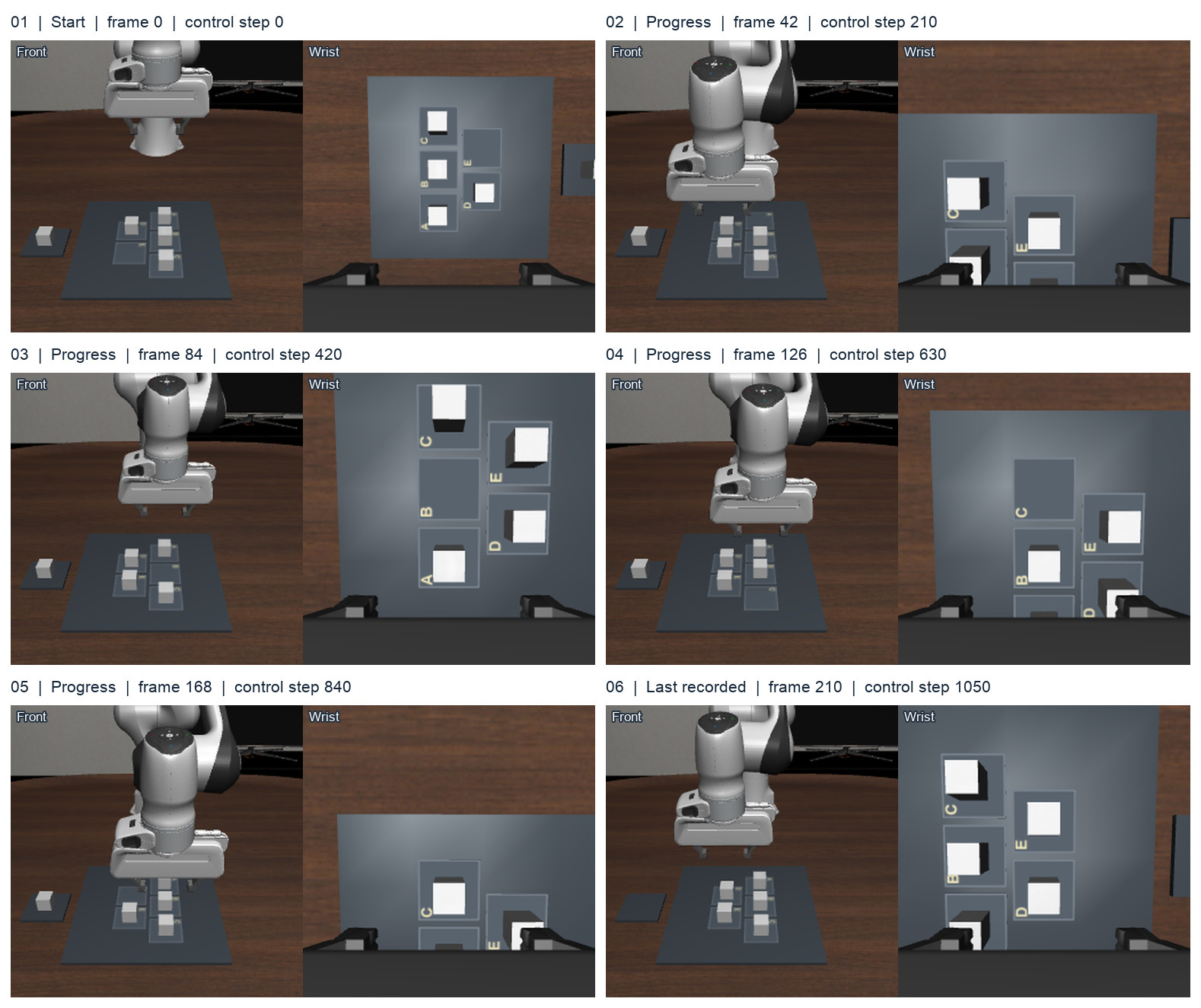}
\caption{Compatibility rearrangement. Six recorded observations from the demonstration.}
\label{fig:timeline-37}
\end{figure}
\clearpage

\end{document}